\documentclass[10pt]{article}
\usepackage[utf8]{inputenc}
\usepackage[T1]{fontenc}
\usepackage{geometry}
\usepackage{indentfirst}
\usepackage{amssymb}
\usepackage[overload]{empheq}
\usepackage{amsmath}
\usepackage{amsthm}
\usepackage{graphicx}
\usepackage{float}
\usepackage{tikz}
\usetikzlibrary{trees, positioning, matrix, decorations.pathreplacing,calc, shapes.geometric, arrows.meta}
\usepackage{amsfonts}
\usepackage{etoolbox}
\usepackage{setspace}
\usepackage[most]{tcolorbox}
\usepackage{xcolor}
\usepackage{color}
\usepackage{stmaryrd}
\usepackage{tabularx,multirow}
\usepackage{marvosym}
\usepackage[linesnumbered, ruled, vlined, noend]{algorithm2e}
\usepackage{fancybox}
\usepackage{multicol}
\usepackage{adjustbox}
\usepackage{enumitem}
\usepackage{tocloft}
\usepackage{natbib}
\usepackage{booktabs}
\usepackage{multirow}
\usepackage{makecell}
\usepackage{booktabs}
\usepackage{siunitx}
\usepackage{tablefootnote}
\usepackage{microtype}

\usepackage{tocloft}

\definecolor{apricot}{rgb}{0.98, 0.81, 0.69}
\definecolor{gray}{rgb}{0.5,0.5,0.5}
\definecolor{lavenderblue}{rgb}{0.8, 0.8, 1.0}
\definecolor{paleblue}{rgb}{0.69, 0.93, 0.93}
\definecolor{davygrey}{rgb}{0.20,0.20,0.20}
\definecolor{aquamarine}{rgb}{0.5, 1.0, 0.83}
\definecolor{bittersweet}{rgb}{0.87, 0.36, 0.51}

\definecolor{triangle}{HTML}{F8CECC}
\definecolor{circle}{HTML}{E1D5E7}
\definecolor{square}{HTML}{D5E8D4}
\definecolor{rouge}{HTML}{AE5862}
\definecolor{gris}{HTML}{c4c4c4} 

\definecolor{violet}{HTML}{9d84b5}
\definecolor{vert}{HTML}{70a17d}
\definecolor{highlight}{HTML}{e8becd}

\newtcolorbox{mygraybox}{%
  boxrule=0pt,
  colback=gray!10,
  colframe=gray!50,
  sharp corners,
  enhanced,
  left=5mm,
  right=5mm,
  top=3mm,
  bottom=3mm,
}

\theoremstyle{plain}

\usepackage[unicode=true,bookmarks=true,bookmarksopen=true]{hyperref}
\usepackage{hyperref}
\usepackage{algpseudocode}
\hypersetup{
    colorlinks=true,
    linktoc=all,
    urlcolor=blue,
    citecolor=blue,
    linkcolor=black,
}

\makeatletter

\renewcommand{\algocf@Vline}[1]{% 
  \strut\par\nointerlineskip%
  \algocf@push{\skiprule}%
  \hbox{\bgroup\color{gris}\vrule\egroup%
    \vtop{\algocf@push{\skiptext}%
      \vtop{\algocf@addskiptotal #1}\bgroup\color{gris}\Hlne\egroup}}\vskip\skiphlne% 
  \algocf@pop{\skiprule}%
  \nointerlineskip}%
\renewcommand{\algocf@Vsline}[1]{%
  \strut\par\nointerlineskip%
  \algocf@bblockcode%
  \algocf@push{\skiprule}%
  \hbox{\bgroup\color{gris}\vrule\egroup%
    \vtop{\algocf@push{\skiptext}%
      \vtop{\algocf@addskiptotal #1}}}%
  \algocf@pop{\skiprule}%
  \algocf@eblockcode%
}

\patchcmd{\ps@plain}{\thepage}{\textcolor{white}{\thepage}}{}{}

\def\@makechapterhead#1{%
  {\parindent \z@ \raggedright \normalfont
    \interlinepenalty\@M
    \Huge \bfseries #1\par\nobreak
    \vskip 20\p@
  }}
\makeatother

\begin{document}

\twocolumn[
  \begin{@twocolumnfalse}
    \begin{Large}
A supervised learning filter for column selection in column generation-and-enumeration 

\vspace*{7pt}

algorithm
\end{Large}

\vspace*{15pt}

Sabrina Akniou$^{1\,2\,\ast}$\hspace*{7pt} Zsuzsanna Róka$^{1}$\hspace*{7pt} Nicolas Jozefowiez$^{3}$ \hspace*{7pt}Pierre Laroche$^{1}$\hspace*{7pt} Anass Nagih$^{2}$ 
\vspace*{5pt}
\\$^1$ Université de Lorraine, CNRS, LORIA, F-57000 Metz, France
\\$^2$ Université de Lorraine, LCOMS, Metz, France
\\$^3$ Univ. Lille, CNRS, Inria, Centrale Lille, UMR 9189 CRIStAL, F-59000 Lille, France
\\\texttt{sabrina.akniou@univ-lorraine.fr}

\vspace*{15pt}


\begin{abstract}
In set partitioning formulations where columns are sequences, column generation followed by enumeration produces candidate column sets that can reach several tens of millions of elements, of which only a few belong to an optimal solution. We propose XGBEnum, a supervised filter based on boosted decision trees. It ranks each enumerated column based on its attributes and its overlap with the linear and integer solutions of the restricted master problem, then retains only a fixed fraction of the columns before solving the final integer linear program. The learning takes into account the strong class imbalance through a weighted loss function, subsampling, and cross-validation grouped by instance. On instances of the vehicle routing problem with time windows, retaining $15\%$ of the columns, XGBEnum achieves the optimal value on $93.55\%$ of test instances, compared to $77.63\%$ for ranking by reduced cost, with a maximum optimality gap of $0.84\%$ instead of $3.31\%$. The total solver time is $1.56$ times lower than with this ranking. To identify the source of this gain, we analyze the importance of the features, and find that the reduced cost and the two overlap features alone account for more than half of the total gain of the model. A parameter-free rule, derived from this analysis, achieves $89.25\%$. Most of the gain comes from overlap with the restricted master problem solutions, but learning provides a gain and eliminates large gaps. Without problem-specific features, the filter still achieves $90.97\%$, suggesting that it can be transposed to other set partitioning problems.
\end{abstract}
    \vspace{2em} 
  \end{@twocolumnfalse}
]

\section{Introduction}\label{sec:introduction}

Column generation (CG) is the reference method for solving the linear relaxation of set partitioning formulations with an exponential number of variables, as encountered in vehicle routing and crew scheduling problems \citep{Ford1958, DantzigWolfe1960, desaulniers2005book}. It optimizes over a restricted master problem (RMP), which a pricing problem enriches with columns of negative reduced cost. To obtain integer solutions, it is embedded in branch-and-price (BP) or branch-price-and-cut algorithms (BPC) \citep{Barnhart1998,Costa2019}. \citet{Baldacci2008} proposed an alternative to branching, later extended to the vehicle routing problem with time windows (VRPTW) by \citet{Baldacci2011}. Once a lower bound $z_{LB}$ and an upper bound $z_{UB}$ are known, all columns whose reduced cost, computed from the dual values associated with $z_{LB}$, does not exceed the gap between bounds, given by $\gamma = z_{UB} - z_{LB}$, are enumerated. A mixed-integer linear program (MILP) is then solved on this pool. No column from a solution with cost lower than $z_{UB}$ is discarded, so the MILP on the pool is exact. We refer to this scheme as column generation-and-enumeration.
\\~\\\indent Column enumeration is a standard component of BP algorithms \citep{Contardo2014, Costa2019, Pessoa2020}, but the enumerated pool itself has received much less attention than other components of branch-and-price. In particular, learning methods have targeted column selection, pricing, and branching, but, to our knowledge, not the reduction of the enumerated pool generated after CG before the final MILP. Moreover, the enumerated pool is highly imbalanced. On the Solomon $R1$ instances, without cutting planes, the pool reaches $53$ million columns, while at most six of them belong to the optimal solution (Table \ref{tab:solomon-r1}). This paper uses this context as a controlled environment to answer two questions.  Does a lightweight learned model identify the key columns better than reduced cost alone, and at what cost in solution quality? And, since a learned model is only useful if it does better than a deterministic heuristic, does it provide more than a simple combination of its most informative features?

\subsection{Column enumeration as a controlled experimental environment}

The size of the enumerated pool depends on the gap $\gamma$, and therefore on the quality of the lower bound. Exact algorithms control it in two ways. First, they tighten the lower bound at a reasonable computational cost, thanks to relaxation by $ng$-routes \citep{Baldacci2011}, subset-row cuts \citep{Jepsen2008}, and their limited-memory variants \citep{Pecin2017a,Pecin2017b}, which reduce the impact of these cuts on the pricing problem. Second, modern BPC algorithms do not stop at enumeration at the root. They branch until the gap of a node is small enough to enumerate \citep{Pecin2017a,Costa2019,Pessoa2020}, and eliminate variables by reduced cost fixing \citep{Contardo2014,Pessoa2020}. Thanks to $ng$-routes and subset-row cuts, \citet{Baldacci2011} obtain a final reduced problem of $6214$ routes for instance $R112$, while our enumeration without cuts produces nearly $40$ million columns for the same instance. This choice is deliberate. We do not propose a method competing with state-of-the-art exact algorithms. We use enumeration without cuts as a test bench controlled environment that combines together three properties that are difficult to obtain otherwise. First, with complete enumeration, columns part of the optimal solution are always present, and any loss of quality is associated to the filter. Second, solving the MILP on the complete pool provides exact labels for learning and an exact reference for evaluation. Finally, the pools are large, ranging from about $10^3$ to more than $5 \cdot 10^7$ columns, and the reduced costs of their columns part of the optimal solution are dispersed. It is precisely in this environment that ranking columns by reduced cost becomes unreliable.
\\~\\\indent Selecting a subset of columns before solving an integer program is an established primal heuristic in CG \citep{joncour2010,Sadykov2019}. Large pools of candidate columns also appear well beyond post-enumeration, such as columns accumulated during CG, routes collected by metaheuristics, or shifts enumerated in personnel scheduling \citep{Rastgar2025}. A filter that relies only on the attributes of the columns and on the RMP solutions is therefore not connected to the enumeration scheme. The controlled environment allows us to measure its behavior exactly before using it in such contexts.
\subsection{Learning to select columns and reduce problems}

Machine Learning (ML) is increasingly used to support combinatorial optimization algorithms \citep{bengio2021}. In the context of CG, it has mostly been integrated to speed up the convergence of the linear relaxation. An initial line of work learns which columns to add to the RMP at each iteration. \citet{Morabit2021} mimic, through a graph neural network (GNN), an expert solving a selection MILP. \citet{Chi2022} and \citet{Yuan2024} formulate the selection as a Markov decision process solved by reinforcement learning, retaining one and five columns, respectively, among ten candidates at each iteration. \citet{fang2023}, on the other hand, learn which columns to remove from the RMP. Other works predict dual values to stabilize CG \citep{kraul2023}, select arcs from the pricing network \citep{morabit2022}, or learn a pricing heuristic \citep{Shen2022}. These methods act during CG, on repeated decisions at each iteration, and target the linear relaxation. Our context is different, since we consider a static pool of several tens million columns that must be evaluated only once, after enumeration, and the target is the final integer solution.
\\~\\\indent A second line of work uses a predictor to reduce the decision space before calling an exact solver, a paradigm that \citet{Spieckermann2025} called \textit{Reduce-then-optimize}. It has been applied to binary variables of generic MILPs \citep{Ding2020,Nair2021} and to edges of routing problems. \citet{sun2021} thus eliminate $85\%$ of the edges from traveling salesman problem (TSP) instances for a gap of $0.44\%$, and \citet{guckel2026} up to about $90\%$ of candidate edges from TSP and CVRP instances. Two works are closer to ours. \citet{sun2023} classify, using features built per column, sampled columns for the graph coloring problem, before solving a restricted MILP. \citet{Rastgar2025} restrict the shifts of a covering model for personnel scheduling to those that appear in optimal solutions of similar historical instances. They eliminate, with a $k$-nearest-neighbors approach, on average up to $85.5\%$ of the shift variables, for an average cost increase of about $1.2\%$. Our filter differs from these approaches in three ways. It acts following the exact test on reduced cost, on a pool that is proven to contain an optimal solution. Its columns are sequences whose feasibility and cost depend on the order of visits. Finally, it evaluates each column based on its own attributes and its relationship to RMP solutions, without requiring the instance to look like previously solved instances.
\\~\\\indent The evaluation of a pool of several tens of millions of columns shifts the main constraint from model expressiveness to inference phase. GNNs are the natural alternative, but they are not well suited to this context. On one hand, the bipartite graph of columns and constraints associated with a pool of several tens of millions of columns has more than $10^8$ edges. This requires sampling or partitioning, whose cost would compete with that of the MILP we are trying to lighten. On the other hand, this representation encodes each column as the unordered set of elements it covers \citep{Gasse2019, Morabit2021}, while the order of visits determines its feasibility and cost. The features we propose, based on arcs, retain this information. Lightweight models based on hand-crafted features have been repeatedly used for problem reduction in operations research \citep{sun2021,sun2023}. \citet{morabit2022} retained a random forest, a neural network not providing significant gain. \citet{Ding2020} report the same average precision with XGBoost and with their graph convolutional network on set covering instances, although the network remains better on average across all problem classes. Boosted decision trees remain very competitive on tabular data \citep{grinsztajn2022, shwartzziv2022}. They evaluate each column independently, at a linear cost in the size of the pool and without constructing a global graph, and the importance of their variables remains interpretable. By these considerations, we retain XGBoost \citep{Chen2016}. Yet a learned model must provide more than a hand-crafted rule. We compare the proposed model, named XGBEnum, not only to the ranking by reduced cost but also to a parameter-free linear combination of the reduced cost and the overlap features, denoted LinEnum, derived from the feature importance analysis.
\subsection{Contributions and organization of the paper}

We study, in the controlled environment of column generation-and-enumeration without cuts, a supervised filter that ranks enumerated columns and retains a fixed fraction before solving the final MILP. This filter is a primal heuristic, since it gives up the guarantee of optimality of complete enumeration, and the environment allows us to measure exactly this loss. We focus on set partitioning formulations whose columns depend on the order of elements, and we evaluate the approach on the VRPTW. Our contributions are as follows: 
\begin{enumerate}[label=(\roman*)]
  \item Features that relate each enumerated column with respect to the linear and integer optimal solutions of the RMP, and XGBEnum, a gradient boosting classifier that combines them with attributes of the considered problem; 
  \item A learning and evaluation protocol adapted to an extreme class imbalance. It relies on cost-sensitive learning, sampling, grouped cross-validation by instance, and ranking metrics;
\item An analysis of feature importance, which shows that three generic features dominate the model, that is the reduced cost and the two overlap features. From this, we derive a parameter-free linear rule that captures a large part of XGBEnum's gain over ranking by reduced cost, with XGBEnum still providing a significant improvement beyond that;
\item An ablation study, which shows that the filter remains well ahead of reduced-cost ranking without problem-specific attributes, and isolates the effect of learning from that of the features.
\end{enumerate}

The remainder of the paper is organized as follows. Section \ref{sec:cg-e} recalls the set partitioning formulation and column generation-and-enumeration algorithm. Section \ref{sec:column-selection} presents the learning filter: features, labels, model and training protocol. Section \ref{subsec:application} describes its application to the VRPTW and the instances used, and Section \ref{sec:experiments} reports numerical results, including a comparison with a parameter-free rule derived from feature importance and an ablation study. Section \ref{sec:conclusion} discusses the scope of the results and perspectives. Without loss of generality, we focus on a minimization context.
\section{Column generation-and-enume-ration algorithm}\label{sec:cg-e}

This section establishes the mathematical formulation and column generation-and-enumeration algorithm to address large-scale sequence based combinatorial optimization problems. Section \ref{sec:math-form-col-gen} presents a set partitioning formulation with sequence based columns, where element order impacts column feasibility and cost, and solved via CG. Section \ref{sec:col-enum} details the a posteriori column enumeration procedure introduced by \citep{Baldacci2008}.

\subsection{Mathematical Formulation and Column Generation}\label{sec:math-form-col-gen}

We consider a set partitioning formulation with sequence based columns whose linear relaxation is solved via CG. This section formally defines this mathematical structure and establishes the notation used throughout the paper. Let $\mathcal{C}$ be a finite set. We define the universe of all possible ordered sequences as
$$
  \mathcal{C}^+ \,\, := \,\, \bigcup_{k = 1}^{\vert \mathcal{C} \vert} \mathcal{C}^k,
$$
where $\mathcal{C}^k$ represents the set of all ordered sequences of length $k \in \mathbb{N}^\ast$ that can be formed from elements of $\mathcal{C}$. Each element $r\in \mathcal{C}^+ $ is an ordered $k$-tuple $(i_1, i_2, \ldots, i_k)$ with $i_j \in \mathcal{C}$ for all $j \in \{1, 2, \ldots, k\}$. Let $\Omega \subseteq \mathcal{C}^+$ be the set of all feasible sequences, according to the specific combinatorial optimization problem being addressed. The set $\Omega$ is defined as the collection of all sequences that satisfy a problem-specific feasibility predicate $\mathcal{P} : \mathcal{C}^+ \to \{0,1\}$, such that
$$
\Omega \,\, := \,\, \{r \in \mathcal{C}^+ \,\, | \,\, \mathcal{P}(r) = 1\}.
$$
Let $c : \Omega \to \mathbb{R}_+$ be a cost function. We then introduce the binary vector decision variable $\lambda = (\lambda_r)_{r\in \Omega} \in \{0,1\}^{\vert\Omega\vert}$, where
$$
    \lambda_r \,\, = \,\, \left\{
        \begin{array}{l l}
            1 & \text{if the column $r$ is selected,}\\
            0 & \text{otherwise,}
        \end{array}
    \right.
$$
and let $\alpha \in \{0,1\}^{\vert\mathcal{C}\vert \times \vert\Omega\vert}$ be the binary matrix such that $\alpha_{ir} = 1$ if and only if $i \in r$, for $r \in \Omega$. The set partitioning formulation is then given by the Master problem $(MP)$, 
\begin{align}[left=(MP)\hspace*{7pt}\empheqlbrace\hspace*{10pt}]
  \min & \hspace{10pt}\displaystyle{\sum_{r \,\in\, \Omega} c(r) \lambda_r } \label{eq:sprmp-obj} \\[5pt]
  \text{s.t.} & \hspace{10pt}\displaystyle{\sum_{r \, \in \,\Omega} \alpha_{ir} \lambda_r = b_i}, &  \forall i \in \mathcal{C} \label{eq:sprmp-ct-1} \\[5pt]
  & \hspace{10pt} \lambda_r \in \{0,1\}, & \quad \forall r \in \Omega,\label{eq:sprmp-ct-3} 
\end{align}
where $b_i \in \mathbb{R}$ is the constraint right-hand side value associated with $i \in \mathcal{C}$. We denote by $z^\ast$ the optimal value of $(MP)$, and by $\Omega^\ast := \{r \in \Omega \,\,\vert \,\, \lambda_r = 1\}$ an optimal solution of $(MP)$. In practice, $\Omega$ is exponential in $\vert \mathcal{C} \vert$, making $(MP)$ difficult to solve directly. We therefore relax the integrality constraints \eqref{eq:sprmp-ct-3} and solve the resulting LP via CG, where each $r \in \Omega$ is called a \textit{column}. We restrict to a subset $\Omega' \subseteq \Omega$, which produces the Restricted Master Problem $(RMP)$, defined as follows:
\begin{align}[left=(RMP)\hspace*{7pt}\empheqlbrace\hspace*{10pt}]
  \min & \hspace{10pt}\displaystyle{\sum_{r \in \Omega'} c(r) \lambda_r} \label{eq:sprmplp-obj} \\[7pt]
  \text{s.t.} & \hspace{10pt}\displaystyle{\sum_{r \in \Omega'} \alpha_{ir} \lambda_r \,\, = \,\, b_i}, &  \quad \forall i \in \mathcal{C} \label{eq:sprmplp-ct-1} \\[7pt]
  & \hspace{10pt} 0 \,\, \leq \,\lambda_r \,\, \leq \,\, 1, & \quad \forall r \in \Omega' \label{eq:sprmplp-ct-3}
\end{align}
The RMP is solved iteratively via CG. At each iteration, solving $(RMP)$ yields the dual variables $\pi_i \in \mathbb{R}$, $\forall i \in \mathcal{C}$, associated with the constraints \eqref{eq:sprmplp-ct-1}. The reduced cost of a column $r \in \Omega$ is:
$$
\begin{array}{c c c c l}
\bar{c} & : & \Omega & \longrightarrow & \mathbb{R}  \\
& & r & \longmapsto & \bar{c}(r) \,\, := \,\, c(r) - \displaystyle{\sum_{i \in \mathcal{C}} \alpha_{ir} \pi_i}.
\end{array}
$$
Then, identifying columns in $\Omega \backslash \Omega'$ with a negative reduced cost suffices to check for potential additions to $\Omega'$, which is equivalent to solving the following pricing problem:
$$
(PP) \,\,\, \min_{r \in \Omega \backslash \Omega'} \bar{c}(r) \,\, = \,\,\min_{r \in \Omega \backslash \Omega'}  \left( c(r) \,\, - \,\, \sum_{i \in \mathcal{C}} \pi_i \cdot \alpha_{ir} \right).
$$
If the optimal value of $(PP)$ is negative, then we add the corresponding column to $\Omega'$ and repeat the process. When no additional columns with negative reduced costs can be generated, we have found an optimal solution to the linear relaxation of the set partitioning problem $(MP)$. We denote by $z^\ast_{LP}$ the optimal value of $(RMP)$, and by $\Omega^\ast_{LP} := \{r \in \Omega' \,\,\vert \,\, 0 < \lambda_r \leq 1\}$ an optimal solution of $(RMP)$. As previously stated, CG provides a solution that may be fractional due to the relaxation of integrality constraints, and needs to be embedded in a global scheme, such as post-column enumeration, to find an integer solution. Let us describe, with more details, the column generation-and-enumeration procedure, introduced by \cite{Baldacci2008}.
\subsection{A Posteriori column enumeration process}\label{sec:col-enum}

We first solve the linear relaxation $(RMP)$ using CG, which yields an optimal value $z_{LP}^\ast$. Let $z_{UB}$ be an upper bound. Recall that $z^\ast$ is the optimal value of $(MP)$. It yields $z_{LP}^\ast \,\,\leq\,\, z^\ast \,\,\leq\,\, z_{UB}$. Once the CG procedure is completed, column enumeration method proposed by \cite{Baldacci2008} is applied to identify all columns whose reduced cost lies below the duality gap $\gamma := z_{UB} - z_{LP}^\ast$. Let us define $\Omega^E := \{r \in \Omega \backslash \Omega ' \,\, \vert \,\, \bar{c}(r) \,\leq \, \gamma\}$ be the set of all enumerated columns below $\gamma$. The RMP is then augmented with the enumerated columns, after which we move from the relaxation to an integer formulation. Finally, the RMP is solved as a MILP, so that we obtain the value
\begin{multline*}
  \hspace*{-7pt}z^\ast_{IPE} \,\, := \,\, \min \left\{ \sum_{r \in \Omega' \cup \Omega^E} c(r) \lambda_r \,\,\Big\vert\,\, \sum_{r \in \Omega' \cup \Omega^E} \alpha_{ir} \lambda_r \,\,=\,\, b_i,\right. 
  \\ \left.\forall i \in \mathcal{C} \,\, \text{ and } \,\, \lambda_r \in \{0,1\}, \forall r \in \Omega' \cup \Omega^E  \right\}.
\end{multline*}
\indent The quality of the heuristic solution used to compute the upper bound $z_{UB}$ can significantly impact the size of the enumerated pool $\Omega^E$, as well as the different techniques to compute $z^\ast_{LP}$. A large duality gap $\gamma$ can lead to an exponential growth in the number of columns that satisfy the reduced cost criterion, resulting in high runtimes and memory costs. However, regardless of the thresholding strategy, the size of the enumerated column set stays large, which makes the RMP hard to solve when combined with these new columns. 
\\~\\\indent To illustrate this point, our preliminary experiments on the $R1$ instances of \citet{Solomon1987} for the VRPTW show an imbalance between the size of the enumerated column set $\Omega^{E}$ and the subset of columns part of the optimal solution ($\Omega^E \cap \Omega^*$). Table \ref{tab:solomon-r1} summarizes these results. It reports the lower bound $z_{LP}$ obtained by CG and its relative quality, $\%z_{LP} := 100.0 \cdot z_{LP} / z^\ast$, where $z^\ast$ is the optimal integer objective value. While the number of generated valid columns reaches several million for a single instance, fewer than a dozen are required to form the optimal solution. In order to reduce the search space for solving the RMP, we propose a supervised learning approach to select a subset of enumerated columns to reduce solver time while maintaining solution quality.

\begin{table}
    \centering
    \sisetup{group-separator={,}} 
    \begin{tabular}{c c c c c}
        \toprule
        Instance & $z_{LP}$ & $\%z_{LP}$ & {$\vert \Omega^E\vert$} & {$\vert \Omega^E \cap \Omega^\ast \vert$} \\
        \midrule
        R$101$ & $1636.39$ & $99.61$ & $126,179$ & $0$ \\
        R$102$ & $1472.81$ & $100$ & $0$ & $0$ \\
        R$103$ & $1211.27$ & $99.81$ & $35,970$   & $1$ \\
        R$104$ & $961.436$ & $98.45$ & $7,773,588$ & $5$ \\
        R$105$ & $1352.27$ & $99.37$ & $87,619$   & $2$ \\
        R$106$ & $1232.46$ & $99.44$ & $612,262$  & $4$ \\
        R$107$ & $1058.46$ & $98.85$ & $3,115,683$ & $6$ \\
        R$108$ & $917.199$ & $97.77$ & $53,223,668$ & $6$ \\
        R$109$ & $1139.3$ & $98.91$ & $321,740$  & $4$ \\
        R$110$ & $1061.22$ & $98.96$ & $2,816,870$ & $4$ \\
        R$111$ & $1039.3$ & $98.65$ & $2,130,077$ & $2$ \\
        R$112$ & $931.132$ & $97.61$ & $39,874,639$ & $4$ \\
        \bottomrule
    \end{tabular}
    \caption{Comparison of enumerated columns and enumerated columns used in the optimal solution of $(MP)$ for instances of type $R1$ of Solomon.}
    \label{tab:solomon-r1}
\end{table}
\section{Column selection in column enumeration}\label{sec:column-selection}

This section presents the architecture of the proposed ML filter for column enumeration approach. By selecting promising columns among a large set, we aim to reduce the number of decision variables from $\Omega^E$, and therefore accelerate the RMP resolution. We first establish the overview of the methodological pipeline in Section \ref{subsec:framework-overview}. We then detail the feature engineering process in Section \ref{subsec:feature-engineering}. Following this, we describe the process of label and data collection for training the model in Section \ref{sec:data-collection}. We then justify the selected learning architecture and its cost-sensitive objective function in Section \ref{subsec:model-selection}. Finally, Section \ref{subsec:data-sampling} details the data sampling strategy and cross-validation procedure implemented to handle class imbalance and ensure model generalizability. The metrics used to evaluate the model's performance are presented in Section \ref{subsec:eval-metrics}.

\subsection{Filter overview and methodological pipeline}\label{subsec:framework-overview}

\begin{figure*}[t]
    \centering
    \includegraphics[scale=0.9]{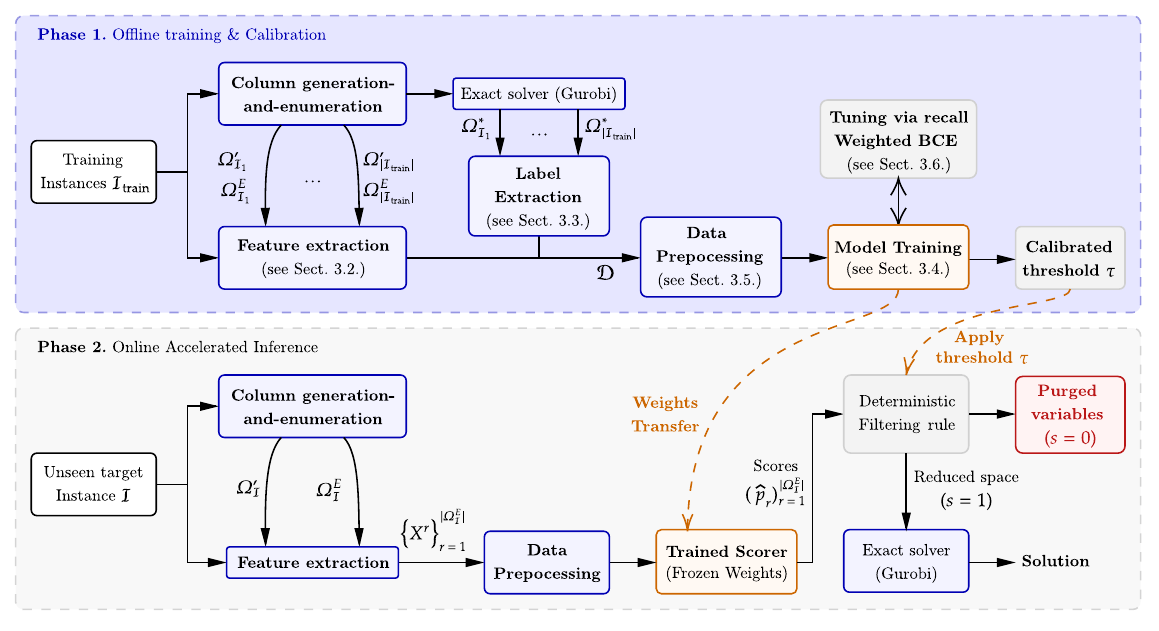}
    \caption{Overview of our proposed ML framework for column selection in column enumeration.}
    \label{fig:pipeline}
\end{figure*}

The primary objective of the proposed ML model is to filter the decision space $\Omega^E$, thus reducing the solver runtimes while trying to preserve the solution quality. Let $\mathcal{I}$ denote a specific problem instance. For this given instance $\mathcal{I}$, let us recall that $\Omega'_\mathcal{I}$ denotes the set of columns generated during the CG process, and $\Omega^E_{\mathcal{I}}$ be the set of columns enumerated for $\mathcal{I}$, with $\Omega'_\mathcal{I} \cap \Omega^E_{\mathcal{I}} = \emptyset$. The model is trained as a binary classifier to predict, for each column $r \in \Omega^E_{\mathcal{I}}$, whether it belongs to the optimal solution $\Omega^\ast_\mathcal{I}\subseteq \Omega'_\mathcal{I} \cup \Omega^E_{\mathcal{I}}$. The predicted scores are then used to rank the columns and select a subset from $\Omega^E_{\mathcal{I}}$ to include in the RMP, which is solved as a MILP to obtain an integer solution. The final goal is to achieve a significant reduction in the number of columns considered by the solver, while maintaining the quality of the obtained solution. Figure \ref{fig:pipeline} provides a visual representation of the methodological pipeline of the filter. It illustrates the flow of data and the interaction between the different components of the system, from feature engineering to model training and evaluation.
\\~\\\indent We are in the case of supervised learning with binary classification, where the objective is to predict whether a column from $\Omega^E_{\mathcal{I}}$ is used in the optimal solution of $(MP)$. Let $n_f \in \mathbb{N}_+$ be the number of features. Let $\mathcal{D}_{\mathcal{I}} = \{(X^r, y_r)\}_{r=1}^{\vert \Omega^E_{\mathcal{I}} \vert}$ be the dataset related to instance $\mathcal{I}$, where $X^r = (x_j^r)_{j = 1}^{n_f}$ represents the feature vector associated with column $r \in \Omega^E_{\mathcal{I}}$, and $y_r \in \{0,1\}$ represents the label associated with column $r \in \Omega^E_{\mathcal{I}}$, which indicates whether the column $r$ is used in $\Omega^\ast_{\mathcal{I}}$. Let $\mathcal{D} = \bigcup_{\mathcal{I} \in \mathcal{I}_{\mathrm{train}}} \mathcal{D}_{\mathcal{I}}$ be the dataset obtained by aggregating the datasets of all training instances $\mathcal{I}_{\mathrm{train}}$. To build the training data, we first solve the RMP as a MILP over the full augmented space $\Omega'_\mathcal{I} \cup \Omega^E_{\mathcal{I}}$ to obtain the optimal solution $\Omega^\ast_\mathcal{I}$. We then extract the feature vector $X^r$ for each column $r \in \Omega^E_{\mathcal{I}}$, and assign a label $y_r = 1$ to each column $r \in \Omega^E_{\mathcal{I}}$ that is part of the optimal solution $\Omega^\ast_\mathcal{I}$, and $y_r = 0$ otherwise. This process is repeated for all instances in the training set $\mathcal{I}_{\mathrm{train}}$, resulting in a labeled dataset $\mathcal{D}$ that can be used to train the predictive model, implemented as an XGBoost classifier. The model acts as a mapping function $\varphi: \mathbb{R}^{n_f} \rightarrow [0, 1]$, which processes the feature vector $X^r$ for each column $r \in \Omega^E_{\mathcal{I}}$ to output a predicted probability $\hat{p}_r = \varphi(X^r)$ (see Section \ref{subsec:model-selection}). Here, $\hat{p}_r\in [0,1]$ represents the predicted probability that column $r$ is used in the optimal solution of $(MP)$. During the training phase, we calibrate the proportion $\tau \in (0,1]$ of selected columns that we will use during the inference\footnote{In machine learning, \textit{inference} denotes runtime evaluation of a pre-trained model on a new instance.} phase.

~\\\indent During the inference phase, the predictive model outputs a probability $\hat{p}_{r}$ for each column. Instead of filtering columns using a fixed probability threshold, the model uses these scores to rank the columns within the instance. Let $\rho = (\rho_1, \rho_2, \dots, \rho_{\vert \Omega^E_{\mathcal{I}} \vert})$ denote the permutation of the column indices sorted in descending order of their predicted probabilities. Then a deterministic filtering function builds a selection vector $s \in \{0, 1\}^{\vert \Omega^E_{\mathcal{I}} \vert}$, and retains exactly the top $\lfloor \tau \cdot \vert \Omega^E_{\mathcal{I}} \vert \rfloor$ highest-ranked columns. That is, for a column $r$ positioned at rank $j$ in the sorted permutation $\rho$, the final selection decision $s_{\rho_j}$ is defined as follows:
$$
s_{\rho_j} = \begin{cases}
1 & \text{if } j \leq \lfloor \tau \cdot \vert \Omega^E_{\mathcal{I}} \vert \rfloor \\
0 & \text{otherwise}.
\end{cases}
$$
Finally, the decision to keep a column in the restricted search space depends strictly on its relative rank within the instance $\mathcal{I}$, regardless of its predicted label. As illustrated in the inference phase of Figure \ref{fig:pipeline}, columns assigned $s = 0$ are discarded from the formulation, while the $\lfloor \tau \cdot \vert \Omega^E_{\mathcal{I}} \vert \rfloor$ selected columns $(s = 1)$ define the restricted decision space, which is thus solved by the MILP solver. For readability, we omit, in the following, the subscript $\mathcal{I}$, and we refer to $\Omega'$, $\Omega^E$ and $\Omega^\ast$ instead of $\Omega'_\mathcal{I}$, $\Omega^E_{\mathcal{I}}$ and $\Omega^\ast_\mathcal{I}$, respectively.
\subsection{Feature engineering}\label{subsec:feature-engineering}

Features are defined from the enumerated columns $\Omega^E$ and from the current RMP (without the columns of $\Omega^E$). Each column $r \in \Omega' \cup \Omega^E$ is first described by $f+2$ base attributes $F^r = \left(c(r), \bar{c}(r), \phi_1(r), \ldots, \phi_{f}(r)\right)$, where $c(r)$ is the cost of the column, $\bar{c}(r)$ is the reduced cost, and $\phi_1, \ldots, \phi_{f}$ are problem-specific. Concatenating the vectors $F^r$ for all $r \in \Omega'$ gives the matrix
$$
F \,=\, \left(\begin{array}{c c c}
F^{r_1} & \cdots & F^{r_{\vert\Omega'\vert}}
\end{array} \right)^T \,\,\in\,\, \mathbb{R}^{\vert\Omega'\vert \times (f+2)},
$$
whose row $F^r$ describes one column $r$, and where $F_j = (F^r_j)_{r \in \Omega'}$ is the vector of values of the $j$-th feature over all columns of $\Omega'$. Each column of $\Omega^E$ is then described by its own attributes $F^r$, by local features relating it to the RMP solutions, and by contextual features, which describe the global context of the problem instance and are shared across all columns.

\subsubsection{Contextual features}\label{subsubsec:contextual-feat}

The contextual features concern the aggregated features of the columns of $\Omega'$. Namely we take the mean $\mu(\cdot)$, the standard deviation (std) $\sigma(\cdot)$, the minimum value and maximum value of $F$. We then define the following vector of contextual features:
$$
\mathcal{V} \,\, := \,\, \bigcup_{j = 1}^{f + 2} \left(\mu(F_j), \sigma(F_j), \min(F_j), \max(F_j)\right)
$$
$\mathcal{V}$ depends only on the instance and is therefore shared by all columns of $\Omega^E$. The next section details the local features used in our approach.

\subsubsection{Local features}

Let us now characterize each column of $\Omega^E$. In addition to the set of features $F^r$ that characterize each column $r \in \Omega^E$, we define features that capture the interaction between columns in $\Omega^E$ and a selected subset of columns in $\Omega'$. After preliminary data analysis on several instances, we observed that the columns of the optimal solution share a large part of their pairs of consecutive elements with the columns used in the RMP solutions. The features importance analysis in Section \ref{subsec:pb-agnos} confirms this observation \textit{a posteriori}. Let $z_{LP}^\ast$ be the optimal value of the linear relaxation of (RMP) and let $\Omega_{LP}^\ast$ be the set of columns used in the optimal solution. Similarly, let $z_{IP}^\ast$ be the optimal value of (RMP) with integrality constraints and let $\Omega_{IP}^\ast$ be the set of columns with value $1$ in the optimal solution.
\\~\\\indent For a column $r = (i_1, \ldots, i_k)$, let $A_r := \{(i_j, i_{j+1}) \,\,\vert\,\, j$ $= 1, \ldots, k-1\}$ be the set of its pairs of consecutive elements. Let
$$
A_{LP} \,=\, \bigcup_{r \in \Omega_{LP}^\ast} A_r
\qquad \text{and} \qquad
A_{IP} \,=\, \bigcup_{r \in \Omega_{IP}^\ast} A_r
$$
be the sets of pairs of consecutive elements used by the columns of $\Omega_{LP}^\ast$ and $\Omega_{IP}^\ast$, respectively. For each column $r \in \Omega^E$, we define the ratio of the number of pairs of consecutive elements of column $r$ that are present in the sets $A_{LP}$ and $A_{IP}$. That is, for each $r \in \Omega^E$, we define the two following features:
$$
\mathrm{overlap}_{LP}(r) = \frac{\sum_{(i,j) \in A_r} \chi_{(i,j) \in A_{LP}}}{\vert A_r \vert},
$$
$$
\mathrm{overlap}_{IP}(r) = \frac{\sum_{(i,j) \in A_r} \chi_{(i,j) \in A_{IP}}}{\vert A_r \vert},
$$
where $\chi_{P}$ is the indicator of a condition $P$, equal to $1$ if $P$ holds and $0$ otherwise. A higher overlap value indicates a greater similarity between the column $r$ and the columns present in $\Omega_{LP}^\ast$ and $\Omega_{IP}^\ast$, respectively. This may suggest that column $r$ is more likely to be part of the optimal solution of $(MP)$. To summarize, for a given instance, the set of features associated with each column $r \in \Omega^E$ is the following feature vector:
$$
X^r \,\, = \,\, F^r \cup \left(\mathrm{overlap}_{LP}(r), \mathrm{overlap}_{IP}(r)\right) \cup \mathcal{V} \,\,\in\,\, \mathbb{R}^{n_f}.
$$
Some of these features are correlated, \textit{e.g.}, the cost and the travel time of a column. This does not affect the predictions of tree ensembles, which select one feature at each split, but the importance of correlated features may be shared between them, which must be kept in mind when interpreting feature importance (Section \ref{subsec:pb-agnos}). We have now defined the features used to characterize the columns of $\Omega^E$. The next section describes the process of generating the target labels for each column, which will be used to supervise the learning process.
\subsection{Target label generation and data collection process}\label{sec:data-collection}

To supervise the learning process, we describe the data collection protocol and the formulation used to map the exact method's solution into binary ground-truth\footnote{Ground-truth represents the verified reference value that the model aims to replicate. In our context, this corresponds to the exact optimal solution obtained from a solver.} labels $y_r$ for each column $r \in \Omega^E$. We associate, for each training instance, a binary label with each column of $\Omega^E$, indicating whether the column is in $\Omega^\ast$. The labeling phase is done automatically, by solving the RMP with the set of columns of $\Omega' \cup \Omega^E$, and annotating with label $y_r = 1$ if the column $r \in \Omega^E$ belongs to $\Omega^\ast$, and with label $y_r = 0$ if $r \in \Omega^E$ does not belong to $\Omega^\ast$. The data collection process, which involves generating a dataset of columns and their corresponding features and labels is presented in Algorithm \ref{alg:4-data-collection}. The algorithm takes as input a set of instances $\mathcal{I}_{\mathrm{train}}$ of the problem. The output of the algorithm is the dataset $\mathcal{D}$, composed of features and associated labels of all training instances. 

\begin{algorithm}[t]
    \LinesNumbered
    \SetNlSty{textnormal}{}{ }
    \caption{Data collection: features and labels extraction}
    \label{alg:4-data-collection}
    \vspace{6pt}
    \KwIn{Instance of the combinatorial optimization problem}
    \vspace{4pt}
    $\mathcal{D} \,\, \leftarrow \,\, \emptyset$ \;
    \vspace{4pt}
    \For{$\mathcal{I} \in \mathcal{I}_{\mathrm{train}}$}{
      rmp $\leftarrow$ runCG($\mathcal{I}$)\label{step:cg-1}\;
      \vspace{4pt}
      $\Omega_{LP}^\ast, z_{LP}^\ast \,\, \leftarrow$ getOptimalSolution(rmp)\;
      \vspace{4pt}
      $z_{UB} \,\, \leftarrow$ getUpperBound($\mathcal{I}$)\label{step:cb}\;
      \vspace{4pt}
      $\Omega' \,\, \leftarrow$ getColumns(rmp)\label{step:cg-2}\;
      \vspace{4pt}
      $\mathcal{V} \,\, \leftarrow \,\, \text{extractContextualFeatures}(\Omega')$\label{step:cont-feat}\;
      \vspace{4pt}
      $\Omega^E \,\, \leftarrow$ $\text{enumerateColumns}(z_{LP}^\ast, z_{UB})$\label{step:enum_process}\;
      \vspace{4pt}
      setToMILP(rmp) \label{step:set_milp}\;
      \vspace{4pt}
      optimize(rmp, $\Omega'$) \label{step:optimize-0}\;
	  \vspace{4pt}
      $\Omega_{IP}^\ast, z_{IP}^\ast \,\, \leftarrow$ getOptimalSolution(rmp)\;
      \vspace{4pt}
      optimize(rmp, $\Omega' \cup \Omega^E$) \label{step:optimize}\;
      \vspace{4pt}
      $\Omega^\ast \,\, \leftarrow \,\, \{r \in \Omega' \cup \Omega^E \,\,\vert \,\, \lambda_r = 1, \lambda_r \in \{0,1\}\}$ \label{step:extract_optimal}\;
      \vspace{4pt}
      \vspace{4pt}
      \For{$r \in \Omega^E$\label{step:dataser-1}}{
        \lIf{$r \in \Omega^\ast \cap \Omega^E$}{
          $y_r \,\, \leftarrow \,\, 1$
        }
        \lElse{
          $y_r \,\, \leftarrow \,\, 0$
        }
        $X^r \,\, \leftarrow \,\, \text{extractColumnFeatures}(r, \Omega_{LP}^\ast, \Omega_{IP}^\ast)$\;
        $X^r \,\, \leftarrow \,\, X^r \cup \mathcal{V}$\;
        $\mathcal{D} \,\, \leftarrow \mathcal{D} \cup \{(X^r, y_r)\}$ \label{step:dataset-2}\;
      }
    }
    \vspace*{6pt}
\end{algorithm}

~\\\indent For each instance, first part of the algorithm (steps $\ref{step:cg-1}-\ref{step:cg-2}$) consists in running the CG algorithm to solve the linear relaxation of the RMP, which yields an optimal solution to the linear relaxation of the set partitioning problem. We then extract the optimal value of the RMP, as well as the set of columns $\Omega'$ that have been generated during the CG process. We also extract the contextual features $\mathcal{V}$ (step $\ref{step:cont-feat}$) from the columns of $\Omega'$. Then, we apply in step $\ref{step:enum_process}$ the column enumeration method to identify all columns whose reduced cost lies below a threshold determined by $z_{LP}^\ast$ and $z_{UB}$. This step follows the column generation-and-enumeration procedure described in Section $\ref{sec:cg-e}$. We then move from the relaxation to an integer formulation by setting and solving the RMP as a MILP (steps $\ref{step:set_milp}-\ref{step:optimize-0}$), which enables us to obtain the set of columns $\Omega^\ast_{IP}$. Since we have the set of enumerated columns $\Omega^E$, we augment the RMP with these columns, and once again we solve the RMP as a MILP (step $\ref{step:optimize}$), which yields the optimal solution of the RMP. We extract the set of columns $\Omega^\ast$ that are used in this optimal solution (step $\ref{step:extract_optimal}$). Finally, with steps $\ref{step:dataser-1}$-$\ref{step:dataset-2}$ we construct the dataset $\mathcal{D}$ by iterating over each column $r\in \Omega^E$, assigning a label $y_r$ based on whether $r$ is in $\Omega^\ast$, extracting the features $X^r$, and adding the pair $(X^r, y_r)$ to the dataset $\mathcal{D}$. The dataset $\mathcal{D}$ generated through this process is used to train the classification model in selecting promising columns from enumerated columns. The next section details the learning architecture and the objective function used to train the model.
\subsection{Learning architecture and objective function}\label{subsec:model-selection}

We use gradient-boosted decision trees, implemented with XGBoost \citep{Chen2016}. As explained in Section \ref{sec:introduction}, this choice is motivated by the size of the pool. Indeed, boosted trees remain very competitive on tabular data and evaluates each column independently at a linear cost in $\vert \Omega^E \vert$ without building a graph. It also provides interpretable variable importance. Moreover,  strong class imbalance can be handled through class weights, \textit{i.e.,} cost-sensitive learning \citep{He2009}, a setting in which boosted trees have been applied successfully \citep{Le2022, Zhang2022}. The model is an ensemble\footnote{In ML, an ensemble refers to a composite model that combines the predictions of multiple base estimators, here regression trees, to achieve better accuracy than any single estimator.} of $M$ regression trees $h_1, \ldots, h_M$, built additively, which maps the feature vector of a column $r \in \Omega^E$ to a score
$$
\begin{array}{c c c c l c l}
\varphi & : & \mathbb{R}^{n_f} & \longrightarrow & [0, 1] \\
& & X^r & \longmapsto & \hat{p}_r \,\, :=\,\, \varphi(X^r) & =&  \sigma(G(X^r)) \\ 
& & & & & = &\displaystyle{\frac{1}{1 + e^{-G(X^r)}}},
\end{array}
$$
where $G$ is the raw margin score:
$$
\begin{array}{c c c c l}
G & : & \mathbb{R}^{n_f} & \longrightarrow & \mathbb{R} \\
& & X^r & \longmapsto & \displaystyle{\sum_{m=1}^M h_m(X^r)},
\end{array}
$$
Since the filter only uses the ranking of the columns within an instance (Section~\ref{subsec:framework-overview}), $\hat{p}_r$ does not need to be a calibrated probability.
\\~\\\indent Since fewer than ten columns among up to millions belong to $\Omega^\ast$ (Table~\ref{tab:solomon-r1}), we train the model with a weighted binary cross-entropy (WBCE) loss function, which increases the weight of the positive class:
$$
\mathcal{L} \,\, := \,\, -\frac{1}{R} \sum_{r = 1}^R \left(\omega \cdot y_r \cdot \ln(\hat{p}_r) + (1 - y_r) \cdot \ln(1 - \hat{p}_r)\right),
$$
where $R$ is the number of training columns, and $\omega \in \mathbb{R}_+$ is the ratio of the number of negative examples to the number of positive examples in the training dataset. This enables us to balance the contribution of each class to the loss function and handle class imbalance during the learning phase. XGBoost minimizes $\mathcal{L}$ together with its standard penalty on tree complexity \citep{Chen2016}. To also reduce the size of the training set, this loss function is combined with an undersampling of the majority class (Section~\ref{subsec:data-sampling}).
\subsection{Data sampling and training protocol}\label{subsec:data-sampling}

To complement the cost-sensitive WBCE loss formulated in Section \ref{subsec:model-selection}, we randomly undersample the majority class of the training set \citep{He2009}, keeping all positive columns and $100$ negative columns for each positive one, \textit{i.e.,} a $1:100$ ratio. This significantly reduces the training set, while the WBCE loss compensates for the remaining imbalance. Test instances are not undersampled, the filter is always evaluated on the complete pool $\Omega^E$. 
\\~\\\indent In order to evaluate the filter's capacity to generalize across unseen instances and to limit the risk of overfitting, we used a cross-validation method \citep{Geisser1975, Stone1974}. Columns of the same instance share the same contextual features $\mathcal{V}$ (Section \ref{subsec:feature-engineering}) and are strongly correlated. Therefore, columns from the same instance are not independent, and a random split at the column level would place columns of the same instance in both the training and validation sets, which is a form of data leakage \citep{Kaufman2011}. We use stratified group $K$-fold cross-validation. The stratification ensures that the class distribution remains consistent across all folds, preserving the original minority-to-majority ratio. The grouping guarantees that all columns belonging to the same instance are kept together within the same fold, either entirely in the training set or entirely in the validation set, then preventing data leakage. Therefore, each cross-validation iteration trains the model on a specific subset of instances and evaluates it on a completely disjoint subset. It measures the generalization ability of the filter. Since the cross-validation folds are built from this undersampled training set, the validation instances are also undersampled. Finally, we have to mention the evaluation metrics and hyperparameter tuning process, which are detailed in the next section. 
\subsection{Training metrics and hyperparameter tuning}\label{subsec:eval-metrics}

In standard supervised learning, the confusion matrix defines classic metrics such as accuracy, precision, and recall \citep{Kohavi1998, Manning2008}. Because of the class imbalance, accuracy is uninformative, since predicting no optimal column already yields an accuracy close to $1$, and precision is low by construction. Since the filter retains the top-ranked columns, we use ranking metrics from information retrieval\footnote{Information Retrieval is a branch of computer science that consists of searching and ranking relevant information within large collections.}. For an instance, let $\rho$ be the ranking of Section \ref{subsec:framework-overview}, and $k = \lfloor \tau \cdot \vert \Omega^E \vert \rfloor$ be the number of enumerated columns retained. We formally define the evaluation metrics as follows: 

\paragraph{Coverage.} Losing a column of $\Omega^E \cap \Omega^\ast$ degrades the objective value. Recall@$k$ \citep[Sections~8.3--8.4]{Manning2008} is the fraction of these columns retained among the $k$ top-ranked ones:
$$
\text{Recall}@k \,=\, \frac{1}{\vert \Omega^E \cap \Omega^\ast \vert} \sum_{j=1}^{k} y_{\rho_j},
$$
where $y_{\rho_j} = 1$ if the column at rank $\rho_j$ belongs to $\Omega^\ast$, and $0$ otherwise. The global Recall is the fraction of columns of $\Omega^E \cap \Omega^\ast$ for which $\hat{p}_r \geq \theta$, with $\theta = 0.5$. 

\paragraph{Ranking Quality.} The Normalized Discounted Cumulative Gain \citep[NDCG,][]{Jarvelin2002} also rewards columns part of the optimal solution placed near the top of the ranking. Discounted Cumulative Gain at rank $k$ ($\text{DCG}@k$) and its ideal counterpart ($\text{IDCG}@k$) are defined as: 
$$
\text{DCG}@k = \sum_{j=1}^{k} \frac{y_{\rho_j}}{\log_2(j + 1)},
$$
\noindent and 
$$
\text{IDCG}@k = \sum_{j=1}^{\min(k, \vert \Omega^E \cap \Omega^\ast\vert)} \frac{1}{\log_2(j + 1)}. 
$$
\noindent The normalized score $\text{NDCG}@k$ is then given by the ratio: 

$$ 
\text{NDCG}@k = \frac{\text{DCG}@k}{\text{IDCG}@k}. 
$$
\noindent Evaluating $\text{NDCG}@k$ at $k = |\Omega^E|$ yields the global NDCG score. 
\\~\\\indent Both metrics are computed per instance and averaged over instances. Finally, the \textit{optimal instance coverage rate} for a ratio $\tau$ is the fraction of instances for which the MILP restricted to the selected columns reaches the optimal value $z^\ast$. Solving one restricted MILP per method, per instance and per value of $\tau$ is costly. When the coverage rate is reported over a range of values of $\tau$, we therefore use a \textit{rank-based criterion}. An instance is covered at ratio $\tau$ if all columns of $\Omega^E \cap \Omega^\ast$ are among the $k$ top-ranked columns. This criterion depends only on the ranking. It is conservative. If an instance is covered, $\Omega^\ast$ remains feasible in the restricted MILP, which therefore reaches $z^\ast$. The hyperparameters are selected by a grid search, which maximizes the mean Recall@$5\%$ over the $K$ validation folds. The model used at inference is the fold model with the highest validation Recall@$5\%$. The proportion $\tau$ is then calibrated with the optimal instance coverage rate (see Section \ref{subsec:learning-dyn}). NDCG@$k$ is only reported as a complementary measure of ranking quality.
\section{Application to the VRPTW}\label{subsec:application}

The VRPTW consists in determining a set of routes for a fleet of vehicles to serve a set of customers. Every route must respect the capacity constraints of the vehicles and the time windows of the customers. The objective is to minimize the total cost of the routes, which is defined, in our context, as the total traveled distance. First, we set the problem statement in Section \ref{sec:problem-statement} and describe the characteristics of instances used for training and testing the model in Section \ref{sec:vrptw-feat-lab-data}. Then, we analyze the learning dynamics and stability of the model under cross-validation in Section \ref{subsec:learning-dyn}.

\subsection{Problem statement}\label{sec:problem-statement}

Let us consider the notation and the problem statement for the VRPTW. In the context of the VRPTW, each column $r \in \Omega$ in the set partitioning formulation represents a feasible vehicle route starting and ending at the depot and visiting a subset of customers. Let $G = \langle V, A \rangle$ be a directed graph, where $V$ is the set of vertices and $A$ the set of arcs. Let $n \in \mathbb{N}_+$ be the number of customers. Let $\mathcal{C} = \{1, ..., n\}$ be the set of customers, and let $s$ be a node representing the depot. It follows that $V = \mathcal{C} \cup \{s\}$. For each customer $i \in \mathcal{C}$, we associate a demand $q_i \in \mathbb{N}$, a time window $[e_i, l_i]$, $e_i < l_i$, and a service time $s_i$. We also associate a time window to the depot $[e_s, l_s]$, $e_s < l_s$. We consider a fleet of vehicles with maximum capacity $Q$. We also associate to each arc $(i,j) \in A$, a cost $c_{ij}$. Moreover, we respectively denote by $d_{ij} > 0$ and $t_{ij} > 0$ the distance and travel time between vertices $i \in V$ and $j \in V$. A route $r$ is defined as a sequence of vertices starting and ending at the depot, and visiting a subset of customers. Let $T_i$ be the service start time at customer $i \in \mathcal{C}$. A route is said to be \emph{feasible} if it satisfies the conditions $(i) - (iii)$ below:
\begin{enumerate}[label=(\roman*)]
\item Each customer $i \in r$ is visited exactly once.
\item The demand of the visited customers does not exceed the vehicle capacity, \textit{i.e.} 
$$\sum_{i \,  \in \,  r} q_i \leq Q.$$
\item The service start time at each customer $j \in r$ is within the time window, \textit{i.e.} $T_j \in [e_j, l_j]$, where $T_j$ is defined as follows for each consecutive pair of customers $(i,j)$ in the route $r$, and where waiting is allowed when arriving before $e_j$:
$$T_j = \max \{ e_j, T_i + s_i + t_{ij} \}.$$
\end{enumerate}
\subsection{Features, labels, data collection, and instances}\label{sec:vrptw-feat-lab-data}

In this section we adapt the filter to the VRPTW. We first describe the instances used for training and testing the filter. We then set the features and labels for the VRPTW.

\subsubsection{Instances}

\begin{table*}[t]
    \centering
    \begin{tabular}{c c ccccc} 
        \toprule
        & & \multicolumn{5}{c}{Distribution of $l_i$ (Complementary Customers)} \\
        \cmidrule(lr){3-7}
        Profile & $[e_i, l_i]$ & $[170,180]$ & $[180,190]$ & $[190,200]$ & $[200,210]$ & $[210,220]$ \\
        \midrule
        $(a)$ & $100\%$ & -- & -- & -- & -- & -- \\
        $(b)$ & $75\%$  & -- & $1\%$  & $12\%$ & $12\%$ & -- \\
        $(c)$ & $50\%$  & -- & $12\%$ & $21\%$ & $15\%$ & $2\%$ \\
        $(d)$ & $25\%$  & $7\%$ & $14\%$ & $34\%$ & $17\%$ & $3\%$ \\
        \bottomrule
    \end{tabular}
    \caption{Time window distribution profiles for categories $1$ and $2$.}
    \label{tab:time-window-distribution}
\end{table*}

\begin{table*}[t]
    \centering
    \begin{tabular}{l l ccccc @{\hspace{0.5cm}} c}
        \toprule
        & & \multicolumn{5}{c}{Profile Type} & \\
        \cmidrule(lr){3-7}
        Category & Type & $(a)$ & $(b)$ & $(c)$ & $(d)$ & $(e)$ & \textbf{Total} \\
        \midrule
        \multirow{2}{*}{Category 1} & Train & 65 & 97 & 91 & 2   & --  & \textbf{255} \\
                                   & Test  & 92  & 58  & 68  & 1   & --  & \textbf{219} \\
        \midrule
        \multirow{2}{*}{Category 2} & Train & 90 & 114 & 77 & --  & --  & \textbf{281} \\
                                   & Test  & 64  & 83  & 84  & --  & --  & \textbf{231} \\
        \midrule
        \multirow{2}{*}{Category 3} & Train & --  & --  & --  & --  & 14  & \textbf{14}  \\
                                   & Test  & --  & --  & --  & --  & 15   & \textbf{15}   \\
        \midrule
        \multirow{2}{*}{\textbf{Total}} & \textbf{Train} & \textbf{155} & \textbf{211} & \textbf{168} & \textbf{2} & \textbf{14} & \textbf{550} \\
                                        & \textbf{Test}  & \textbf{156}  & \textbf{141}  & \textbf{152}  & \textbf{1}  & \textbf{15}  & \textbf{465} \\
        \bottomrule
    \end{tabular}
    \caption{Distribution of generated instances: Type profiles per Category split by Train and Test sets.}
    \label{tab:instances-transposed}
\end{table*}

We use two groups of instances. The first group consists of the Solomon instances of types $R1$ and $RC1$ with $100$ customers \citep{Solomon1987}. We exclude $R102$ and the type $C$ instances, for which CG already yields an integer optimal solution, so that no column is enumerated. We also exclude R$101$, for which the MILP over $\Omega'$ is already optimal. None of the enumerated columns belongs to the optimal solution. The $18$ remaining instances provide a comparison on standard benchmarks. The $RC1$ instances, absent from training, form an out-of-distribution test set.
\\~\\\indent The second group contains $1015$ instances generated from the $R1$ instances, split into $550$ training and $465$ test instances. They have been designed to verify that the proposed filter is able to explore the search space and not simply reproduce reduced-cost sorting. On Solomon instances, the columns part of the optimal solution almost always have the lowest reduced costs, so a filter that explores the space and one that sorts by reduced cost give the same solution. By modifying the structure of the time windows, the generated instances also include cases where columns that are part of the optimal solution have higher reduced costs, which allows distinguishing the two behaviors. The test instances are designed to be fair regarding all methods. They are randomly generated with the same generators as the training instances. They form three categories, each sharing the coordinates, demands and service times of a subset of $R1$ instances: Category $1$ (derived from $R101$ - $R104$), Category $2$ (derived from $R105$ - $R108$), and Category $3$ (derived from $R109$ - $R112$). They differ only in their time window distribution. Categories $1$ and $2$ have four distinct time window distribution profiles, as summarized in Table \ref{tab:time-window-distribution}. Within these profiles, a set proportion of customers is assigned an individual standard time window $[e_i, l_i]$. For Category $1$, these bounds are defined by $e_i \in [10, 190]$ and $l_i \in [e_i, e_i + 20]$, whereas for Category $2$, $e_i \in [10, 180]$ and $l_i \in [e_i, e_i + 40]$. The remaining complementary proportion of customers are assigned a window covering $[0, l_i]$, where the upper bound $l_i$ is set independently across five intervals between $[170,180]$ and $[210,220]$ according to the profile probabilities. For example, under Profile $(b)$ of Category $1$, $75\%$ of customers receive a standard window, while the remaining $25\%$ have their upper bound $l_i$ distributed across $[180,190]$, $[190,200]$, and $[200,210]$ with respective proportions of $1\%$, $12\%$, and $12\%$. Category $3$ (Profile $(e)$) uses a uniform random distribution of time windows over the entire horizon. Table \ref{tab:instances-transposed} gives the number of instances per category and profile.

\subsubsection{Features}

For the VRPTW, each route $r = (i_1, \ldots, i_k)$ is completed with the depot $s$ at both ends, so that $A_r$ also contains the arcs $(s, i_1)$ and $(i_k, s)$, and $A_r \subseteq A$. The problem-specific features of a route $r$ are its travel time $\phi_1 = t(r)$ and its load $\phi_2 = q(r)$. We also introduce the barycenter of the columns present in the sets $\Omega_{LP}^\ast$ and $\Omega_{IP}^\ast$. Let $m_{LP}$ be an application that associates to each arc the number of times it is involved in the set of columns of the optimal solution of (RMP), 
$$
\begin{array}{c c c c l}
m_{LP} & : & A_{LP} & \longrightarrow & \mathbb{N}^\ast \\[5pt]
& & (i,j)  & \longmapsto & \displaystyle{\sum_{r \in \Omega_{LP}^\ast} \chi_{(i,j) \in r}}.
\end{array}
$$
Then, we determine the barycenter of the columns present in the sets $\Omega_{LP}^\ast$ and $\Omega_{IP}^\ast$. Let $U_i = (u_i,v_i) \in \mathbb{R}^2$ be the coordinates of a node $i \in V$, the barycenters are defined on the arcs and are weighted by the number of times an arc is involved in the set of columns of an optimal solution. Thus, the barycenters of the relaxed and integer solution are defined respectively by the two following expressions:
$$
\begin{array}{c c l}
B_{LP} & = & \left(u^{LP}_{\mathrm{bar}}, v^{LP}_{\mathrm{bar}}\right) \\[5pt]
& = & \displaystyle{\frac{\sum_{(i,j) \in A_{LP}} m_{LP}(i,j) \cdot (U_i + U_j)}{2 \cdot \sum_{(i,j) \in A_{LP}} m_{LP}(i,j)} \,\,\in \,\,  \mathbb{R}^2,}
\end{array}
$$
$$
B_{IP} = \left(u^{IP}_{\mathrm{bar}}, v^{IP}_{\mathrm{bar}}\right) =  \frac{\sum_{(i,j) \in A_{IP}} \left(U_i + U_j\right)}{2 \cdot \vert A_{IP} \vert} \,\,\in \,\, \mathbb{R}^2.
$$
\indent We define the interaction features between the columns of $\Omega^E$, $\Omega_{LP}^\ast$ and $\Omega_{IP}^\ast$. For each column $r \in \Omega^E$, with barycenter $B_r = (u_r,v_r)$, we extract the distances from $B_r$ to the barycenter of the optimal relaxed solution and the optimal integer solution, respectively, \textit{i.e.}, 
\begin{equation}\label{eq:feature-barycenter-relax}
\mathrm{dist}_{LP}(r) = \sqrt{(u^{LP}_{\mathrm{bar}} - u_r)^2 + (v^{LP}_{\mathrm{bar}} - v_r)^2},
\end{equation}
\begin{equation}\label{eq:feature-barycenter-entire}
\mathrm{dist}_{IP}(r) = \sqrt{(u^{IP}_{\mathrm{bar}} - u_r)^2 + (v^{IP}_{\mathrm{bar}} - v_r)^2}.
\end{equation}
For the VRPTW, the feature vector $X^r$ is completed with these two distances, which are not aggregated in $\mathcal{V}$. The traveled distance is not used, as it equals the cost $c(r)$. The features used are reported in the Table \ref{tab:features-summarized}. Features and labels are then obtained with Algorithm \ref{alg:4-data-collection}.

\begin{table*}[t]
\centering
\begin{tabular}{@{} l l c c @{}}
\toprule
\textbf{Feature name} & \textbf{Notation} & \textbf{Domain} & \textbf{Scope} \\
\midrule
\multicolumn{4}{@{}l}{\textbf{Local features (one value per enumerated column $r \in \Omega^E$)}} \\[5pt]
Cost (traveled distance) & $c(r)$ & $\mathbb{R}_+$ & Generic \\
Reduced cost & $\bar{c}(r)$ & $[0, \gamma]$ & Generic \\
Travel time & $t(r)$ & $\mathbb{R}_+$ & VRPTW \\
Load & $q(r)$ & $\llbracket 0, Q \rrbracket$ & VRPTW \\
Arc overlap with the LP solution of the RMP & $\mathrm{overlap}_{LP}(r)$ & $[0, 1]$ & Generic \\
Arc overlap with the integer solution of the RMP & $\mathrm{overlap}_{IP}(r)$ & $[0, 1]$ & Generic \\
Distance to the barycenter of the LP solution & $\mathrm{dist}_{LP}(r)$ & $\mathbb{R}_+$ & VRPTW \\
Distance to the barycenter of the integer solution & $\mathrm{dist}_{IP}(r)$ & $\mathbb{R}_+$ & VRPTW \\
\midrule
\multicolumn{4}{@{}l}{\textbf{Contextual features (one value per instance, computed over the columns of $\Omega'$)}} \\[5pt]
Statistics of the cost & $\mu(c), \sigma(c), \min(c), \max(c)$ & $\mathbb{R}^4$ & Generic \\
Statistics of the reduced cost & $\mu(\bar{c}), \sigma(\bar{c}), \min(\bar{c}), \max(\bar{c})$ & $\mathbb{R}^4$ & Generic \\
Statistics of the travel time & $\mu(t), \sigma(t), \min(t), \max(t)$ & $\mathbb{R}^4$ & VRPTW \\
Statistics of the load & $\mu(q), \sigma(q), \min(q), \max(q)$ & $\mathbb{R}^4$ & VRPTW \\
\bottomrule
\end{tabular}
\caption{Features used for the VRPTW: $n_f = 8 + 16 = 24$ for XGBEnum. Generic features are available for any set partitioning formulation with sequence based columns solved by CG, and VRPTW-specific features rely on the travel times, demands or customer coordinates.}
\label{tab:features-summarized}
\end{table*}

\subsubsection{Ground-truth}

To provide exact labels, the pool $\Omega^E$ must contain an optimal solution. The linear relaxation is solved by CG with the $ng$-route relaxation \citep{Baldacci2011}, with neighborhoods of size $\Delta = 8$. The resulting bound $z^\ast_{LP}$ is used to compute the enumeration threshold $\gamma$, and only elementary routes are enumerated. As $\vert \Omega^E \vert$ grows quickly with $\gamma$, we enumerate with an increasing threshold rather than with $z_{UB}$. For $\beta > 0$, let $v := z^\ast_{LP} \cdot (1 + \beta)$ be a tentative upper bound on $z^\ast$, which may be smaller than $z^\ast$, and let $\gamma := v - z^\ast_{LP}$. In Algorithm \ref{alg:4-data-collection}, $z_{UB}$ is replaced by $v$ in the enumeration step. We enumerate $\Omega^E$ with this threshold and solve the MILP over $\Omega' \cup \Omega^E$, of value $z^\ast_{IPE}$. If $z^\ast_{IPE} \leq v$, then $z^\ast_{IPE} = z^\ast$, since no column with reduced cost above $\gamma$ can belong to a solution of cost at most $v$. Otherwise, $\beta$ is increased and the procedure is repeated. In the resulting pools, the average ratio of positive to negative columns is $1:215\,000$, reduced to $1:100$ in the training set by undersampling (see Section \ref{subsec:data-sampling}). In the next section, we analyze the training phase in order to calibrate the proportion $\tau$ of retained columns and to ensure that the model is able to generalize to unseen instances.
\subsection{Training phase and proportion of retained columns calibration} \label{subsec:learning-dyn}

We check that the model captures patterns rather than memorizing noise within the training data. For the training phase, we set the parameter $\theta = 0.5$ in our experiments. The model is monitored through a $10$-fold cross-validation protocol. It evaluates both its stability during training and its ability to generalize to unseen instances. This section first presents the behavior of the training and validation loss, with their key descriptive statistics. We then detail the calibration of the proportion $\tau$ of retained columns, showing how this value handles search-space reduction and maintains solution quality.
\\~\\\indent To evaluate the learning process, the training and validation log-loss values were recorded across all epochs. Under $10$-fold cross-validation, the model converges rapidly without overfitting, both decrease and stabilize together. Mean training loss reaches $0.1659$ against a mean validation loss of $0.1801$ (a $0.0142$ or $7.88\%$ generalization gap). The low validation standard deviation ($0.0243$) shows consistent performance across unseen instances. We then evaluate ranking quality independently of solver execution using Recall and NDCG across the $10$ validation folds. Because pruning must keep columns that are part of the optimal solution, the model must select these columns within the top $k$ positions according to the predictions. Most of the columns part of the optimal solution have a probability $\hat{p}_r \geq \theta = 0.5$, and they are ranked near the top of the instance, as shown by Recall@$k$ and NDCG@$k$ in Table \ref{tab:scorer_metrics}.

\begin{table}[t]
\centering
\begin{tabular}{lccccc}
\toprule
& & \multicolumn{4}{c}{Proportion of kept columns} \\
\cmidrule{3-6}
Metric & Global & @$1\%$ & @$5\%$ & @$10\%$ & @$15\%$ \\
\midrule
Recall & $0.9168$ & $0.6194$ & $0.8855$ & $0.9576$ & $0.9745$ \\
NDCG   & $0.8200$ & $0.6463$ & $0.7865$ & $0.8098$ & $0.8144$ \\
\bottomrule
\end{tabular}
\caption{Validation performance (on $10$-fold undersampled cross-validation) for the global profile and different proportions of kept columns.}
\label{tab:scorer_metrics}
\end{table}

\begin{figure}[t]
    \centering
    \includegraphics[scale=1]{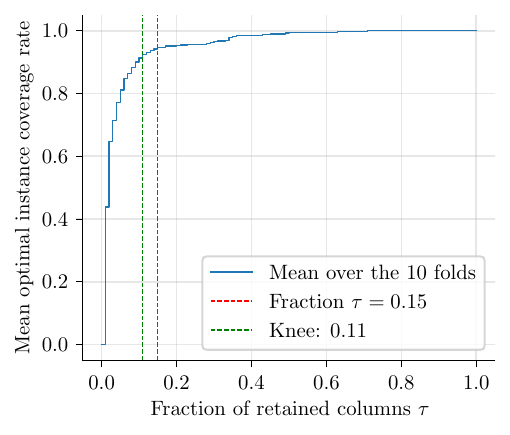}
    \caption{Mean optimal instance coverage rate (rank-based criterion, see Section \ref{subsec:eval-metrics}) over the undersampled validation folds, as a function of the fraction $\tau$ of retained columns.}
    \label{fig:threshold_calibration}
\end{figure}

~\\\indent In order to test this scoring procedure, we calibrate the proportion $\tau$ of retained columns, to select the most promising columns before the MILP resolution. Figure \ref{fig:threshold_calibration} shows the mean optimal instance coverage rate across the validation folds as a function of the selected column fraction. An elbow appears at $\tau = 0.11$, identified with the Kneedle detection algorithm \citep{Satopaa2011}. We set $\tau = 0.15$ in the following experiment to keep a margin against data variation during the inference phase. At this point, the filter removes $85\%$ of the search space. This reduction preserves a mean Recall@$15\%$ of $0.9745$, as reported in Table \ref{tab:scorer_metrics}, while keeping NDCG@$15\%$ at $0.8144$. Increasing the number of selected columns yields only marginal gains in instance coverage while increasing solver cost. Table \ref{tab:scorer_metrics} also reports the metrics for different values of $\tau$.

\section{Numerical experiments}\label{sec:experiments}

This section details numerical experiments on the VRPTW to evaluate the scalability, generalization, and exploration abilities of the proposed filter under class imbalance. We focus on VRPTW because its duality gap is difficult to close without cutting planes or branching. Then, the column enumeration generates a large column set to test our filter. We aim to show that the proposed model does not merely replicate standard reduced-cost heuristic, but explores different regions of the search space. In Section \ref{subsec:solomon-val}, we evaluate the filter's validity by testing it on Solomon $R1$ and $RC1$ type. To evaluate its scalability, the filter is stress-tested on generated instances in Section \ref{subsec:stress-test}, focusing on search space exploration and solution quality. Finally, the Section \ref{subsec:pb-agnos} measures the contribution of the features, compares XGBEnum to a parameter-free rule derived from it, and evaluates the genericity of the architecture through an ablation study.
\\~\\\indent All tests were performed on a Linux laptop equipped with an Intel Core Ultra $7$ $165$H processor (up to $5.0$ GHz) and an NVIDIA RTX $2000$ Ada Generation Laptop GPU ($8$ GB VRAM). Column generation-and-enumeration is implemented in C++$17$, and the features of each column are computed during its construction. The filter is implemented in Python $3.10$ with XGBoost $3.1.3$. All linear and integer programs are solved with Gurobi $13.0.0$. All restricted MILPs, as well as inference and sorting for TopK, LinEnum and XGBEnum, are executed from Python with the same parameters. To evaluate the performance of our proposed method, denoted as XGBEnum, we compare it against a reduced-cost heuristic baseline, denoted as TopK. This heuristic selects the $k$ columns from $\Omega^E$ with the lowest reduced costs to integrate into the RMP. The figures of Section \ref{subsec:stress-test} also report a third ranking, LinEnum, which sorts the columns by a parameter-free linear combination of the reduced cost and of the two overlap features of Section \ref{subsec:feature-engineering}. Since this rule is derived from the feature importance analysis, it is defined and discussed in Section \ref{subsubsec:lin-rule}. Then, Section \ref{subsec:stress-test} only reports its position relative to TopK and XGBEnum. Finally, XGBAbl denotes XGBEnum retrained without problem-specific features, which serves as an ablation study in Section \ref{subsec:ablation-study}. All approaches are evaluated on the same set of instances, comparing solution quality and runtime. The quality of the solutions provided by all methods is assessed relative to the exact optimal solution of the RMP, obtained by considering the complete set of columns $\Omega^E$ provided by column generation-and-enumeration algorithm. The performance of all heuristics is then analyzed based on their optimality gap, number of instance solved to optimality, MILP solver time, and inference time of the model. The optimality gap is defined as follows:
$$
\frac{z_{\mathrm{heuristic}} - z^\ast}{z^\ast} \times 100,
$$
where $z_{\mathrm{heuristic}}$ is the value of the RMP obtained by either XGBEnum, LinEnum, TopK or XGBAbl. Optimality gaps and solver times are obtained by solving the restricted MILP at $\tau = 0.15$. Coverage rates reported as a function of $\tau$ use the rank-based criterion of Section \ref{subsec:eval-metrics}.

\subsection{Validation on benchmark instances}\label{subsec:solomon-val}

We first compare XGBEnum, TopK and the exact method on the $18$ Solomon instances of types $R1$ and $RC1$ with a non-empty pool. This step checks that the proposed filter generalizes to known instances while preserving solution quality. The $RC1$ instances are not used for training and are an out-of-distribution test set. This evaluation measures the model's ability to generalize to unseen instances under a distribution shifts. Performance is reported using the best bound found by the solver, the optimality gap (\%) relative to the best bound provided by the exact method, and the final solver execution time. We also report the number of enumerated columns $\vert \Omega^E \vert$ and the number of selected columns $k$ for both heuristics, where we recall that $\tau = 0.15$. The results are summarized in Tables \ref{tab:comparison-quality} and \ref{tab:comparison-time}.

\begin{table*}[t]
\centering
\makebox[\textwidth][c]{
\begin{tabular}{lccccccccccc}
\toprule
\multirow{2}{*}{Instance} & \multicolumn{2}{c}{\makecell{Column generation-\\and-enumeration}} & \multicolumn{1}{c}{} & \multicolumn{1}{c}{TopK} & \multicolumn{1}{c}{XGBEnum} \\
\cmidrule(lr){2-3} \cmidrule(lr){5-5} \cmidrule(lr){6-6}
& Time (s) & $\vert \Omega^E \vert$ & $k$ & Time (s) & Time (s) \\
\midrule
R103 & $1.478$ & $35,970$ & $5,395$ & $0.853$ & $0.953$ \\
R104 & $998.748$ & $7,773,588$ & $1,166,038$ & $365.203$ & $196.764$ \\
R105 & $3.129$ & $87,619$ & $13,142$ & $2.018$ & $2.607$ \\
R106 & $20.270$ & $612,262$ & $91,839$ & $6.031$ & $6.751$ \\
R107 & $1582.575$ & $3,115,683$ & $467,352$ & $94.059$ & $457.527$ \\
R108 & $10459.1568$ & $53,223,668$ & $7,983,550$ & $4160.488$ & $4158.256$ \\
R109 & $63.761$ & $321,740$ & $48,261$ & $19.275$ & $13.178$ \\
R110 & $182.129$ & $2,816,870$ & $422,530$ & $41.904$ & $41.622$ \\
R111 & $305.236$ & $2,130,077$ & $319,511$ & $79.079$ & $66.253$ \\
R112 & $10223.258$ & $39,874,639$ & $5,981,195$ & $2847.478$ & $2026.216$ \\
RC101 & $9.987$ & $204,690$ & $30,703$ & $5.615$ & $5.067$ \\
RC102 & $1245.571$ & $13,724,522$ & $2,058,678$ & $246.466$ & $332.632$ \\
RC103 & $290.016$ & $5,291,970$ & $793,795$ & $385.888$ & $165.310$ \\
RC104 & $6807.470$ & $27,225,806$ & $4,083,870$ & $1856.605$ & $1337.863$ \\
RC105 & $450.876$ & $1,556,882$ & $233,532$ & $74.778$ & $56.337$ \\
RC106 & $1154.779$ & $8,029,618$ & $1,204,442$ & $936.555$ & $389.592$ \\
RC107 & $200.185$ & $1,684,265$ & $252,639$ & $49.255$ & $38.742$ \\
RC108 & $22.013$ & $174,090$ & $26,113$ & $16.113$ & $7.902$ \\
\bottomrule
\end{tabular}
}
\caption{Solver resolution Time comparison of Exact Method vs. TopK vs. XGBEnum on Solomon instances of types R$1$ and RC$1$.}
\label{tab:comparison-time}
\end{table*}
\begin{table*}[t]
\centering
\makebox[\textwidth][c]{
\begin{tabular}{lccccccccccc}
\toprule
\multirow{2}{*}{Instance} & \multicolumn{2}{c}{\makecell{Column generation-\\and-enumeration}} & \multicolumn{2}{c}{TopK} & \multicolumn{2}{c}{XGBEnum}  \\
\cmidrule(lr){2-3} \cmidrule(lr){4-5} \cmidrule(lr){6-7} 
& Best Bound & $\vert \Omega^E \vert$
& Best Obj & Gap (\%)
& Best Obj & Gap (\%) \\
\midrule
R103 & $1213.624$ & $35,970$ & $1213.624$ & $0.0000$ & $1213.624$ & $0.0000$ \\
R104 & $976.608$ & $7,773,588$ & $976.608$ & $0.0000$ & $976.608$ & $0.0000$ \\
R105 & $1360.783$ & $87,619$ & $1360.783$ & $0.0000$ & $1360.783$ & $0.0000$ \\
R106 & $1239.372$ & $612,262$ & $1239.372$ & $0.0000$ & $1239.372$ & $0.0000$ \\
R107 & $1070.826$ & $3,115,683$ & $1072.118$ & $0.1207$ & \textcolor{blue}{\textbf{1071.897}} & \textcolor{blue}{\textbf{0.1000}} \\
R108 & $934.900$\textsuperscript{a} & $53,223,668$ & $938.203$ & $0.3533$ & $938.203$ & $0.3533$ \\
R109 & $1151.838$ & $321,740$ & $1151.838$ & $0.0000$ & $1151.838$ & $0.0000$ \\
R110 & $1072.415$ & $2,816,870$ & $1072.415$ & $0.0000$ & $1072.415$ & $0.0000$ \\
R111 & $1053.496$ & $2,130,077$ & $1053.496$ & $0.0000$ & $1053.496$ & $0.0000$ \\
R112 & $953.634$ & $39,874,639$ & $953.634$ & $0.0000$ & $953.634$ & $0.0000$ \\
RC101 & $1623.585$ & $204,690$ & $1623.585$ & $0.0000$ & $1623.585$ & $0.0000$ \\
RC102 & $1466.572$ & $13,724,522$ & $1466.572$ & $0.0000$ & $1466.572$ & $0.0000$ \\
RC103 & $1261.671$ & $5,291,970$ & $1261.671$ & $0.0000$ & $1261.671$ & $0.0000$ \\
RC104 & $1135.480$ & $27,225,806$ & $1135.480$ & $0.0000$ & $1135.480$ & $0.0000$ \\
RC105 & $1518.576$ & $1,556,882$ & $1518.576$ & $0.0000$ & $1518.576$ & $0.0000$ \\
RC106 & $1376.994$ & $8,029,618$ & \textcolor{blue}{\textbf{1376.994}} & \textcolor{blue}{\textbf{0.0000}} & $1377.159$ & $0.0120$ \\
RC107 & $1211.115$ & $1,684,265$ & $1211.115$ & $0.0000$ & $1211.115$ & $0.0000$ \\
RC108 & $1117.527$ & $174,090$ & $1138.362$ & $1.8644$ & \textcolor{blue}{\textbf{1117.527}} & \textcolor{blue}{\textbf{0.0000}} \\
\bottomrule
\end{tabular}
}
\par\smallskip
{\footnotesize\raggedright \textsuperscript{a}Due to the high combinatorial complexity of the instances, on our setup, the solver ran out of memory on $6$ of the $18$ instances. To obtain a complete ground-truth dataset, we increased the virtual memory of the machine (disk paging), which enabled the exact method to prove optimality on $5$ of these memory-intensive cases. For the remaining instance (R108), where convergence was not achieved even after memory extension, we use the best available lower bound as the reference for the gap.\par}
\caption{Solution quality comparison of Exact Method vs. TopK vs. XGBEnum on Solomon instances of types R1 and RC1.}
\label{tab:comparison-quality}
\end{table*}

~\\\indent Both filters reach the optimal value on $15$ of the $18$ instances and differ on three of them only. On RC$108$, TopK misses the optimum by $1.8644\%$, while XGBEnum finds it in half the solver time of TopK. Some columns part of the optimal solution of this instance have large reduced costs and are discarded by TopK, although the pool is small ($174,090$ columns). The failure of reduced-cost ranking is not a matter of pool size. On R$107$, XGBEnum yields a slightly smaller gap ($0.1\%$ against $0.1207\%$) but a longer solver time. On RC$106$, it misses the optimum by $0.012\%$, while TopK finds it, but reduces solver runtime by $58\%$ compared to TopK. On R$108$, both filters return the same solution, $0.3533\%$ above the best lower bound. In the three non-optimal instances, the solution differs from the optimal one only by a local reordering of customer visits.
\\~\\\indent The solver time of XGBEnum is lower than that of TopK on $13$ of the $18$ instances, with a geometric mean speedup of $1.15$ over all instances. On the five other instances, the difference is below $1$s for R$103$, R$105$ and R$106$, and reaches $+363$s on R$107$ and $+86$s on RC$102$. XGBEnum solves the MILP $1.2$ to $8\times$ faster than the exact method. TopK is also faster than the exact method on all instances, except on RC$103$. On most Solomon instances, the columns part of the optimal solution columns have small reduced costs, which explains why TopK already performs well. These instances do not enable us to determine whether XGBEnum does more than sort columns by reduced cost. The Section \ref{subsec:stress-test} answers this question on the generated instances.
\subsection{Exploration capacity on generated instances}\label{subsec:stress-test}

We evaluate the filter's exploration capacity on the $465$ generated test instances, whose pools range from $1,380$ to $9,700,908$ columns. The reduced cost of the columns part of the optimal solution is dispersed, which allows us to assess the ability of XGBEnum to explore the search space and identify relevant columns that are not necessarily the lowest reduced cost. 

\subsubsection{Solution quality and error distribution}

\begin{figure}[t]
    \centering
    \includegraphics[scale=1]{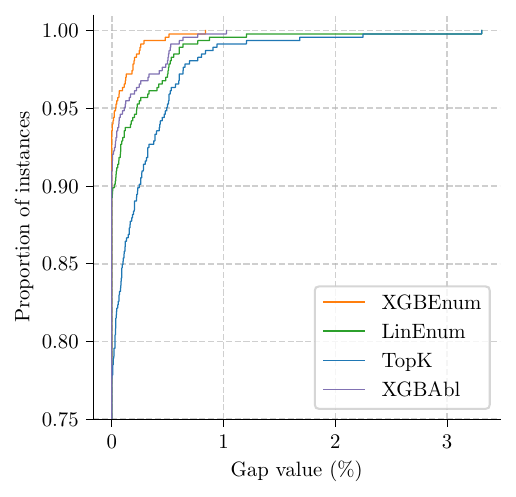}
    \caption{ECDF of the optimality gaps of TopK, LinEnum and XGBEnum on the $465$ generated test instances ($\tau = 0.15$, restricted MILP). LinEnum is defined in Section \ref{subsubsec:lin-rule}, and XGBAbl in Section \ref{subsec:pb-agnos}.}
    \label{fig:ecdf}
\end{figure}

All heuristics are evaluated under the same constraint of retaining $15\%$ of the original variable space. Figure \ref{fig:ecdf} shows the empirical cumulative distribution function (ECDF) of the optimality gaps. TopK reaches the optimal value on $77.63\%$ of the instances. These instances are thus not built against reduced-cost ranking, and most of them remain easy for it. On the others, some columns part of the optimal solution have larger reduced costs. XGBEnum reaches the optimal value on $93.55\%$ of the instances. Over the $465$ instances, XGBEnum is optimal and TopK is not on $78$ instances, while the converse holds on $4$ instances (exact McNemar test \citep{McNemar1947}, $p=7.61 \cdot 10^{-19}$). The ECDF of XGBEnum lies above that of TopK for every gap value. $99\%$ of the instances have a gap below $0.5\%$, and the maximum gap is $0.84\%$, against $3.31\%$ for TopK. As shown by RC108 (Section \ref{subsec:solomon-val}), this situation also occurs on a standard Solomon instance. The parameter-free rule LinEnum (see Section \ref{subsubsec:lin-rule}) lies between TopK and XGBEnum at every gap value. It reaches the optimal value on $89.25\%$ of the instances but keeps the long tail of TopK, with a maximum gap of $3.31\%$.

\subsubsection{Solver and inference time}

\begin{figure}[t]
    \centering
    \includegraphics[scale=1]{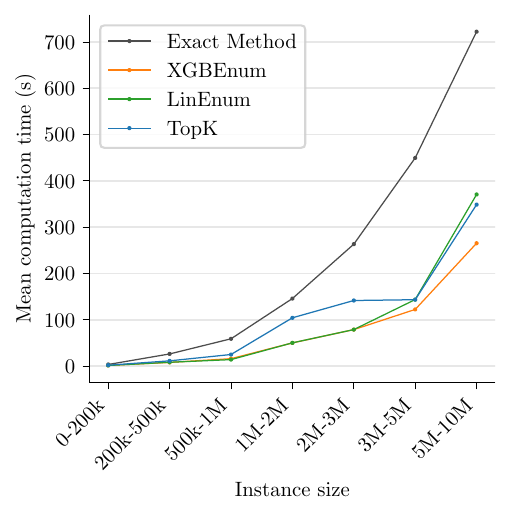}
    \caption{Mean solver time of the restricted MILP as a function of the number of enumerated columns, for the exact method, TopK, LinEnum and XGBEnum ($\tau = 0.15$).}
    \label{fig:solver_time}
\end{figure}

\begin{figure}[t]
    \centering
    \includegraphics[scale=1]{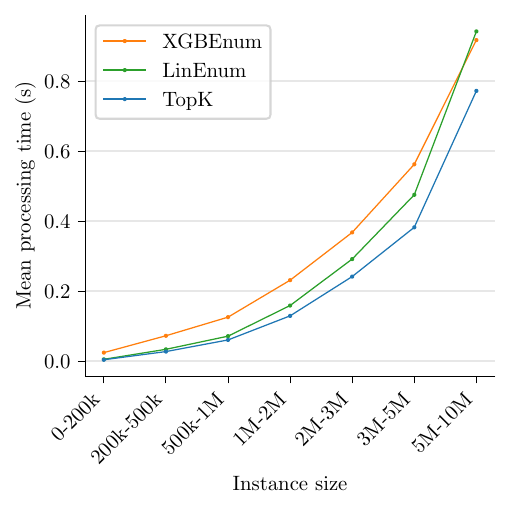}
    \caption{Mean time spent on inference and sorting the columns as a function of the number of enumerated columns, for TopK, LinEnum and XGBEnum.}
    \label{fig:inference_time}
\end{figure}

Figure \ref{fig:solver_time} shows the solver's resolution time of the MILP for the exact method, TopK, XGBEnum and LinEnum as a function of the total number of columns enumerated in the instances, grouped by size intervals. This runtime measures solver execution only, excluding inference and sorting for XGBEnum, and sorting for TopK and LinEnum. All heuristics yield faster solver convergence than the exact approach. Over the $465$ instances, the total solver time is $9,773$s for XGBEnum against $15,242$s for TopK ($1.56\times$ less), and XGBEnum is faster than TopK on $337$ instances, with a geometric mean speedup of $1.27\times$. This suggests that when the columns that are part of the optimal solution have reduced cost range from small to large, XGBEnum's selection identifies them, resulting in faster convergence. The solver times of LinEnum are close to those of XGBEnum in every size class. Section \ref{subsubsec:lin-rule} compares the two rankings. Another important observation provided by Figure \ref{fig:inference_time} is the average time spent on inference and sorting time for XGBEnum, sorting time for TopK, and normalization and sorting for LinEnum. Inference time and ranking the columns takes less than $1$s on average for the three filters, even for the largest pools. Feature extraction time is not included, as it is integrated into the column construction process and does not bring additional cost. 

\subsubsection{Search space exploration}

\begin{figure}[t]
    \centering
     \includegraphics[scale=1]{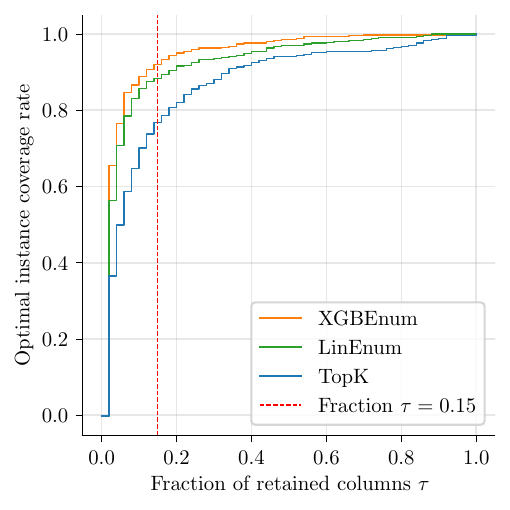}
    \caption{Optimal instance coverage rate (rank-based criterion, see Section \ref{subsec:eval-metrics}) as a function of the fraction $\tau$ of retained columns, for TopK, LinEnum and XGBEnum.}
    \label{fig:coverage_instance_rate}
\end{figure}

Figure \ref{fig:coverage_instance_rate} shows the optimal instance coverage rate of the three filters as a function of $\tau$. XGBEnum is above TopK for every value of $\tau$. If XGBEnum only reproduced the reduced-cost ranking, the two curves would coincide. Their gap shows that XGBEnum retains different columns, whose reduced costs are not among the smallest. The curve of LinEnum lies between those of TopK and XGBEnum, which indicates that part of this divergence is already explained by the overlap features (see Section \ref{subsubsec:lin-rule}). XGBEnum explores the search space beyond the columns with the lowest reduced costs, which leads to better coverage of optimal instances. Section \ref{subsec:pb-agnos} shows that this behavior is mainly explained by the overlap with RMP solutions.
\subsection{Features contribution, parameter-free rule and genericity}\label{subsec:pb-agnos}

To conclude the experimental evaluation, we investigate the source of the filter's performance. We first quantify the contribution of each feature to the trained model. From this analysis, we derive a parameter-free rule that measures what the main features can achieve without learning. Finally, an ablation study measures the contribution of the problem-specific features.

\subsubsection{Feature contribution analysis}

\begin{figure}[t]
    \centering
    \includegraphics[scale=1]{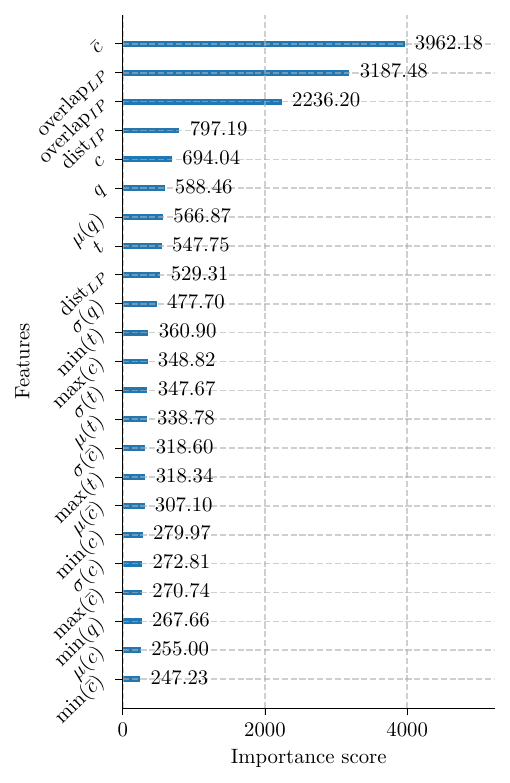}
    \caption{Average gain feature across the total set of $23$ features selected by the trees.}
    \label{fig:feature_importance}
\end{figure}

Figure \ref{fig:feature_importance} illustrates the relative importance score of all $n_f = 24$ features extracted by XGBEnum, ranked in descending order of their average gain during model training. Note that the maximum load over $\Omega'$, which equals the vehicle capacity $Q$ on $96.5\%$ of the training instances, carries almost no information and is not selected. The distribution is dominated by a trio of features. The three highest-ranked features, achieving scores of $3962.18$ for the reduced cost, $3187.48$ for the overlap rate between the arcs of each column of $\Omega^E$ and the columns from $\Omega_{LP}^\ast$, and $2236.20$ for the overlap rate between the arcs of each column of $\Omega^E$ and the columns from $\Omega_{IP}^\ast$, collectively account for $53.6\%$ of sum of the average gain. These top three features are generic in the context of set partitioning formulations with sequence based columns, and capture reduced cost and column interaction properties. Below these three features, the importance scores drop, with the next highest-ranked feature, that is the distance between the barycenter of each column of $\Omega^E$ and the barycenter of the columns from $\Omega_{IP}^\ast$, achieving a score of $797.19$. The fifth feature remains a generic metric, that is the cost of the column, with a score of $694.04$.

~\\\indent The unbalanced distribution of importances shows that the model's decision relies mainly on generic indicators. This raises two questions, addressed in the following two sections: is a simple combination of the three main features sufficient, and how much of the performance stay when problem-specific features are removed?

\subsubsection{A parameter-free rule deduced from feature importance}\label{subsubsec:lin-rule}

The concentration of the gain on three generic features raises a question: does XGBEnum learn more than a simple combination of these three features? To answer this, we deduce from the previous analysis a ranking rule, denoted LinEnum, which uses only these three features. For each column $r \in \Omega^E$, let
$$
\tilde{c}(r) \,\,=\,\, \frac{\bar{c}(r) - \min_{r' \in \Omega^E} \bar{c}(r')}{\max_{r' \in \Omega^E} \bar{c}(r') - \min_{r' \in \Omega^E} \bar{c}(r')} \,\in\, [0,1]
$$
be its normalized reduced cost within the instance.  LinEnum ranks the columns in ascending order of score 
$$
\mathrm{LinEnum}(r) \,=\, \tilde{c}(r) - \mathrm{overlap}_{LP}(r) - \mathrm{overlap}_{IP}(r),
$$
and, like TopK and XGBEnum, retains the $\lfloor \tau \cdot \vert \Omega^E \vert \rfloor$ best-ranked columns. The three terms are in $[0,1]$ and receive the same unit weight. Therefore, the rule has no parameters adjusted on data. It uses neither training instances nor labels. Its only link to learning is the choice of the three features, guided by Figure \ref{fig:feature_importance}. To isolate the role of overlap features, we also evaluate two rules Lin$1$ and Lin$2$ that rank columns by decreasing $\mathrm{overlap}_{LP}(r)$ and by decreasing $\mathrm{overlap}_{LP}(r) + \mathrm{overlap}_{IP}(r)$, respectively, resolving equalities through lower reduced costs.
\\~\\\indent All rules are compared with the rank-based criterion of Section \ref{subsec:eval-metrics}, which allows evaluating them over a range of values of $\tau$ without solving one MILP per rule and per $\tau$. For a homogeneous comparison, TopK and XGBEnum are evaluated with the same criterion in Table \ref{tab:lin-rule} and in Figure \ref{fig:coverage_instance_rate}. At $\tau = 0.15$, the restricted MILP was also solved for TopK, LinEnum,  XGBEnum (Section \ref{subsec:stress-test}), and XGBAbl. The rank-based criterion covers $361$, $415$ and $435$ instances (and $423$ for XGBAbl, see Section \ref{subsec:ablation-study}), respectively, which are exactly the numbers of instances solved to optimality by the restricted MILP. Since a covered instance is necessarily solved to optimality, equal counts imply that the two sets coincide. Lin$1$ and Lin$2$ are evaluated with the rank-based criterion only. Table \ref{tab:lin-rule} reports the coverage rate for several values of $\tau$, and the average Recall@$k$ at $\tau = 0.15$.
\\~\\\indent Used alone, the overlap features are not sufficient, since for $\tau \geq 0.05$, Lin$1$ and Lin$2$ cover fewer instances than TopK. When combined linearly with normalized reduced cost, they increase the coverage rate from $77.63\%$ to $89.25\%$ at $\tau = 0.15$, that is a gain of $11.62$ points. The average Recall@$k$ also improves from $0.856$ to $0.942$, without any learning. Therefore, most of XGBEnum's gain over TopK comes from the overlap features, which situate each enumerated column relative to the RMP solutions. However, the learned model still provides a significant additional gain. At $\tau = 0.15$, XGBEnum covers $93.55\%$ of instances, compared to $89.25\%$ for LinEnum. An exact McNemar test on instances shows $25$ instances covered by XGBEnum alone, versus $5$ covered by LinEnum alone ($p = 3.3 \cdot 10^{-4}$). The decreases from $6.89$ points at $\tau = 0.05$ to $4.3$ points at $\tau = 0.15$. With a smaller number of columns retained, the ranking of the best columns matters more. Learning alone removes the long tail of LinEnum, while problem-specific features increase the optimality rate at $\tau = 0.15$ (see Section \ref{subsec:ablation-study}).
\\~\\\indent The restricted MILP results at $\tau = 0.15$ (Figures \ref{fig:ecdf} and \ref{fig:solver_time}) confirm this. LinEnum fails on fewer instances than TopK ($50$ against $104$), but when it fails, its gaps are as large. The mean gap over non-optimal instances is $0.34\%$ for LinEnum and $0.33\%$ for TopK, and both reach a maximum gap of $3.31\%$, against $0.84\%$ for XGBEnum. On a few instances, columns of the optimal solution combine a large reduced cost with a moderate overlap, and a linear score ranks them too low. The solver times of the two rankings are comparable. LinEnum is slightly faster in geometric mean, but slower in total ($10,997$s against $9,773$s), the difference coming from a few large instances. The quality gain of XGBEnum over LinEnum is therefore not obtained at the cost of solver time.

\begin{table*}[t]
\centering
\begin{tabular}{lccccccc}
\toprule
& \multicolumn{6}{c}{Optimal instance coverage rate (\%) for $\tau =$} & Recall@$k$ \\
\cmidrule(lr){2-7}
Method & $0.01$ & $0.05$ & $0.10$ & $0.15$ & $0.20$ & $0.30$ & $\tau = 0.15$ \\
\midrule
TopK & $24.09$ & $55.48$ & $70.11$ & $77.63$ & $82.15 $ & $88.17$ & $0.856$ \\
Lin$1$ & $19.35$ & $45.81$ & $59.14$ & $67.96$ & $73.33$ & $79.78$ & $0.839$ \\
Lin$2$ & $25.59$ & $51.61$ & $64.73$ & $73.33$ & $77.20$ & $84.30$ & $0.869$ \\
LinEnum & $43.87$ & $75.05$ & $85.81$ & $89.25$ & $91.61$ & $93.55$ & $0.942$ \\
XGBEnum & $\mathbf{47.10}$ & $\mathbf{81.94}$ & $\mathbf{89.03}$ & $\mathbf{93.55}$ & $\mathbf{95.27}$ & $\mathbf{96.56}$ & $\mathbf{0.970}$ \\  
\bottomrule
\end{tabular}
\caption{Optimal instance coverage rate (rank-based criterion, see Section \ref{subsec:eval-metrics}) and average Recall@$k$ of TopK, the parameter-free rules and XGBEnum on the $465$ test instances.}
\label{tab:lin-rule}
\end{table*}

\subsubsection{Ablation study and problem genericity}\label{subsec:ablation-study}

The feature importance analysis shows that the model is mainly based on generic features. To measure the contribution of problem-specific features, we construct a variant of the filter, denoted XGBAbl, which uses only the generic features of Table \ref{tab:features-summarized}. These features are available for any set partitioning formulation with sequence based columns solved by CG. All features derived from problem-specific data are removed, both local and contextual features. There remain $n_f = 12$ features. The model is retrained with the same protocol and then evaluated on the same test instances. Figure \ref{fig:ecdf} compares the ECDFs of gaps for TopK, LinEnum, XGBAbl, and XGBEnum. 
\\~\\\indent With $\tau = 0.15$, XGBAbl reaches the optimal value on $90.97\%$ of instances, compared to $93.55\%$ for XGBEnum and $77.63\%$ for TopK. Its maximum gap is $1.03\%$, compared to $0.84\%$ for XGBEnum and $3.31\%$ for TopK. Therefore, problem-specific features provide a statistically significant but modest gain. XGBEnum is optimal and XGBAbl is not on $14$ instances, the converse is true on $2$ instances (exact McNemar test, $p = 4.2 \cdot 10^{-3}$). However, most of the advantage over TopK is retained without them.
\\~\\\indent The comparison with LinEnum is more instructive, as XGBAbl essentially uses the same information, such as reduced cost and the two overlaps, along with cost and statistics over $\Omega'$. At $\tau = 0.15$, their optimality rates do not differ significantly ($90.97\%$ vs. $89.25\%$, $p = 0.13$). However, learning eliminates the long tail of LinEnum. The maximum gap decreases from $3.31\%$ to $1.03\%$, and the mean gap of non-optimal instances decreases from $0.34\%$ to $0.25\%$. The ECDF of XGBAbl is above that of LinEnum for all gap values. The gain also becomes significant when the number of retained columns is small. According to the rank criterion, XGBAbl covers $80.00\%$ of instances at $\tau = 0.05$ compared to $75.05\%$ ($p = 4.3 \cdot 10^{-4}$), and $50.75\%$ at $\tau = 0.01$ compared to $43.87\%$ ($p = 1.3 \cdot 10^{-4}$). At $\tau = 0.01$, XGBAbl is even greater than XGBEnum ($50.75\%$ vs. $47.10\%$), and then problem-specific features do not improve the ranking of the very first columns.
\\~\\\indent The resolution times of XGBAbl are of the same order as those of XGBEnum. The geometric mean speedup compared to the exact method is $2.51\times$, compared to $2.41\times$. The total time is, however, higher ($12,212$s vs. $9,773$s), due to a few large instances.
\\~\\\indent These results allow us to separate two sources of gain. With comparable information, learning eliminates the large gaps of the linear rule and improves coverage for small number of retained columns. Problem-specific features then increase the optimality rate at $\tau = 0.15$ and further reduce the maximum gap. The filter therefore does not require problem-specific features to yield better results than the reduced cost ranking, suggesting that it can be transposed to other set partitioning formulations with sequence based columns solved by CG. This hypothesis remains to be experimentally confirmed.
\section{Conclusion}\label{sec:conclusion}

In this paper, we studied column selection in set partitioning formulations with sequence based columns, where these columns are produced by column generation-and-enumeration. The proposed filter, XGBEnum, ranks enumerated columns based on their attributes and their overlap with the solutions of the RMP, then retains only a fixed fraction before solving the final integer linear program. Enumeration without cuts provides a controlled framework in which the quality loss due to the filter can be measured exactly.
\\~\\\indent On the VRPTW, while retaining $15\%$ of the columns, XGBEnum reaches the optimal value on $93.55\%$ of the test instances, compared to $77.63\%$ for reduced cost ranking, with a maximum gap of $0.84\%$ instead of $3.31\%$. This gain does not come at the cost of resolution time, and inference takes less than a second, even for the largest pools. Feature importance analysis and the parameter-free LinEnum rule show that most of this gain comes from the reduced cost and the overlap of each column with the solutions of the RMP. Learning provides a significant gain beyond this rule, since it removes the long tail of large gaps. Ablation study shows that it does so even without problem-specific features. The filter then still reaches $90.97\%$ of instances solved to optimality, suggesting that it can be transposed to other set partitioning problems.
\\~\\\indent As a primal heuristic, the filter does not provide an \textit{a priori} bound on the optimality gap. The results were obtained on instances of $100$ customers, and their extension to pools derived from strengthened bounds by cuts remains to be established. Several extensions are envisioned. The first is to evaluate the filter on other set partitioning problems with sequence based columns. Since the filter relies only on column attributes and solutions of the RMP, it can be applied to any set of candidate columns, not just enumeration \textit{a posteriori}. The second extension is to integrate it into the CG itself, to guide the selection of columns added to the RMP. The third is to integrate it into the enumeration process, in order to reduce the number of columns to enumerate and thus the overall solving time.

\let\origclearpage\clearpage
\let\clearpage\relax

\bibliographystyle{plainnat}
\bibliography{export}

\begin{thebibliography}{45}
\providecommand{\natexlab}[1]{#1}
\providecommand{\url}[1]{\texttt{#1}}
\expandafter\ifx\csname urlstyle\endcsname\relax
  \providecommand{\doi}[1]{doi: #1}\else
  \providecommand{\doi}{doi: \begingroup \urlstyle{rm}\Url}\fi

\bibitem[Baldacci et~al.(2008)Baldacci, Christofides, and Mingozzi]{Baldacci2008}
Roberto Baldacci, Nicos Christofides, and Aristide Mingozzi.
\newblock An exact algorithm for the vehicle routing problem based on the set partitioning formulation with additional cuts.
\newblock \emph{Mathematical Programming}, 115\penalty0 (2):\penalty0 351--385, 2008.
\newblock ISSN 1436-4646.
\newblock \doi{10.1007/s10107-007-0178-5}.

\bibitem[Baldacci et~al.(2011)Baldacci, Mingozzi, and Roberti]{Baldacci2011}
Roberto Baldacci, Aristide Mingozzi, and Roberto Roberti.
\newblock New route relaxation and pricing strategies for the vehicle routing problem.
\newblock \emph{Operations Research}, 59\penalty0 (5):\penalty0 1269--1283, 2011.
\newblock \doi{10.1287/opre.1110.0975}.

\bibitem[Barnhart et~al.(1998)Barnhart, Johnson, Nemhauser, Savelsbergh, and Vance]{Barnhart1998}
Cynthia Barnhart, Ellis~L. Johnson, George~L. Nemhauser, Martin W.~P. Savelsbergh, and Pamela~H. Vance.
\newblock Branch-and-price: Column generation for solving huge integer programs.
\newblock \emph{Operations Research}, 46\penalty0 (3):\penalty0 316--329, 1998.
\newblock \doi{10.1287/opre.46.3.316}.

\bibitem[Bengio et~al.(2021)Bengio, Lodi, and Prouvost]{bengio2021}
Yoshua Bengio, Andrea Lodi, and Antoine Prouvost.
\newblock Machine learning for combinatorial optimization: A methodological tour d’horizon.
\newblock \emph{European Journal of Operational Research}, 290\penalty0 (2):\penalty0 405--421, 2021.
\newblock ISSN 0377-2217.
\newblock \doi{10.1016/j.ejor.2020.07.063}.

\bibitem[Chen and Guestrin(2016)]{Chen2016}
Tianqi Chen and Carlos Guestrin.
\newblock {XGBoost}: A scalable tree boosting system.
\newblock In \emph{Proceedings of the 22nd {ACM} {SIGKDD} International Conference on Knowledge Discovery and Data Mining}, pages 785--794, New York, NY, USA, 2016. ACM.
\newblock \doi{10.1145/2939672.2939785}.

\bibitem[Chi et~al.(2022)Chi, Aboussalah, Khalil, Wang, and Sherkat-Masoumi]{Chi2022}
Cheng Chi, Amine~Mohamed Aboussalah, Elias~B. Khalil, Juyoung Wang, and Zoha Sherkat-Masoumi.
\newblock A deep reinforcement learning framework for column generation.
\newblock In S.~Koyejo, S.~Mohamed, A.~Agarwal, D.~Belgrave, K.~Cho, and A.~Oh, editors, \emph{Advances in Neural Information Processing Systems 35 (NeurIPS 2022)}, volume~35, pages 9633--9644. Curran Associates, Inc., 2022.
\newblock \doi{10.52202/068431-0700}.

\bibitem[Contardo and Martinelli(2014)]{Contardo2014}
Claudio Contardo and Rafael Martinelli.
\newblock A new exact algorithm for the multi-depot vehicle routing problem under capacity and route length constraints.
\newblock \emph{Discrete Optimization}, 12:\penalty0 129--146, 2014.
\newblock ISSN 1572-5286.
\newblock \doi{10.1016/j.disopt.2014.03.001}.

\bibitem[Costa et~al.(2019)Costa, Contardo, and Desaulniers]{Costa2019}
Luciano Costa, Claudio Contardo, and Guy Desaulniers.
\newblock Exact branch-price-and-cut algorithms for vehicle routing.
\newblock \emph{Transportation Science}, 53\penalty0 (4):\penalty0 946--985, 2019.
\newblock \doi{10.1287/trsc.2018.0878}.

\bibitem[Dantzig and Wolfe(1960)]{DantzigWolfe1960}
George~B. Dantzig and Philip Wolfe.
\newblock Decomposition principle for linear programs.
\newblock \emph{Operations Research}, 8\penalty0 (1):\penalty0 101--111, 1960.
\newblock \doi{10.1287/opre.8.1.101}.

\bibitem[Desaulniers et~al.(2005)Desaulniers, Desrosiers, and Solomon]{desaulniers2005book}
Guy Desaulniers, Jacques Desrosiers, and Marius~M. Solomon, editors.
\newblock \emph{Column Generation}.
\newblock GERAD 25th Anniversary Series. Springer Science \& Business Media, New York, NY, 2005.
\newblock \doi{10.1007/b135457}.

\bibitem[Ding et~al.(2020)Ding, Zhang, Shen, Li, Wang, Xu, and Song]{Ding2020}
Jian-Ya Ding, Chao Zhang, Lei Shen, Shengyin Li, Bing Wang, Yinghui Xu, and Le~Song.
\newblock Accelerating primal solution findings for mixed integer programs based on solution prediction.
\newblock \emph{Proceedings of the AAAI Conference on Artificial Intelligence}, 34:\penalty0 1452--1459, 2020.
\newblock \doi{10.1609/aaai.v34i02.5503}.

\bibitem[Fang et~al.(2023)Fang, Yuan, Zhang, and Song]{fang2023}
Lichang Fang, Haofeng Yuan, Yuli Zhang, and Shiji Song.
\newblock Accelerating column generation algorithm using machine-learning-based column elimination.
\newblock In \emph{2023 IEEE International Conference on Systems, Man, and Cybernetics}, pages 1945--1950. IEEE, 2023.
\newblock \doi{10.1109/SMC53992.2023.10393948}.

\bibitem[Ford and Fulkerson(1958)]{Ford1958}
L.~R. Ford, Jr. and D.~R. Fulkerson.
\newblock A suggested computation for maximal multi-commodity network flows.
\newblock \emph{Management Science}, 5\penalty0 (1):\penalty0 97--101, 1958.
\newblock \doi{10.1287/mnsc.5.1.97}.

\bibitem[Gasse et~al.(2019)Gasse, Ch{\'e}telat, Ferroni, Charlin, and Lodi]{Gasse2019}
Maxime Gasse, Didier Ch{\'e}telat, Nicola Ferroni, Laurent Charlin, and Andrea Lodi.
\newblock Exact combinatorial optimization with graph convolutional neural networks.
\newblock In H.~Wallach, H.~Larochelle, A.~Beygelzimer, F.~{d'Alch{\'e}-Buc}, E.~Fox, and R.~Garnett, editors, \emph{Advances in Neural Information Processing Systems 32 (NeurIPS 2019)}. Curran Associates, Inc., 2019.
\newblock URL \url{https://proceedings.neurips.cc/paper/2019/hash/d14c2267d848abeb81fd590f371d39bd-Abstract.html}.

\bibitem[Geisser(1975)]{Geisser1975}
Seymour Geisser.
\newblock The predictive sample reuse method with applications.
\newblock \emph{Journal of the American Statistical Association}, 70\penalty0 (350):\penalty0 320--328, 1975.
\newblock \doi{10.1080/01621459.1975.10479865}.

\bibitem[Grinsztajn et~al.(2022)Grinsztajn, Oyallon, and Varoquaux]{grinsztajn2022}
L{\'e}o Grinsztajn, Edouard Oyallon, and Ga{\"e}l Varoquaux.
\newblock Why do tree-based models still outperform deep learning on typical tabular data?
\newblock In S.~Koyejo, S.~Mohamed, A.~Agarwal, D.~Belgrave, K.~Cho, and A.~Oh, editors, \emph{Advances in Neural Information Processing Systems 35 (NeurIPS 2022), Datasets and Benchmarks Track}, pages 507--520. Curran Associates, Inc., 2022.
\newblock \doi{10.52202/068431-0037}.

\bibitem[Gückel et~al.(2026)Gückel, Voigt, and Fontaine]{guckel2026}
Johannes Gückel, Stefan Voigt, and Pirmin Fontaine.
\newblock A supervised learning framework for accelerating solvers and metaheuristics in routing problems.
\newblock \emph{Networks}, 2026.
\newblock \doi{10.1002/net.70079}.

\bibitem[He and Garcia(2009)]{He2009}
Haibo He and Edwardo~A. Garcia.
\newblock Learning from imbalanced data.
\newblock \emph{IEEE Transactions on Knowledge and Data Engineering}, 21\penalty0 (9):\penalty0 1263--1284, 2009.
\newblock ISSN 1041-4347.
\newblock \doi{10.1109/TKDE.2008.239}.

\bibitem[J{\"a}rvelin and Kek{\"a}l{\"a}inen(2002)]{Jarvelin2002}
Kalervo J{\"a}rvelin and Jaana Kek{\"a}l{\"a}inen.
\newblock Cumulated gain-based evaluation of {IR} techniques.
\newblock \emph{ACM Transactions on Information Systems}, 20\penalty0 (4):\penalty0 422--446, 2002.
\newblock \doi{10.1145/582415.582418}.

\bibitem[Jepsen et~al.(2008)Jepsen, Petersen, Spoorendonk, and Pisinger]{Jepsen2008}
Mads Jepsen, Bj{\o}rn Petersen, Simon Spoorendonk, and David Pisinger.
\newblock Subset-row inequalities applied to the vehicle-routing problem with time windows.
\newblock \emph{Operations Research}, 56\penalty0 (2):\penalty0 497--511, 2008.
\newblock \doi{10.1287/opre.1070.0449}.

\bibitem[Joncour et~al.(2010)Joncour, Michel, Sadykov, Sverdlov, and Vanderbeck]{joncour2010}
C.~Joncour, S.~Michel, R.~Sadykov, D.~Sverdlov, and F.~Vanderbeck.
\newblock Column generation based primal heuristics.
\newblock \emph{Electronic Notes in Discrete Mathematics}, 36:\penalty0 695--702, 2010.
\newblock ISSN 1571-0653.
\newblock \doi{10.1016/j.endm.2010.05.088}.
\newblock ISCO 2010 - International Symposium on Combinatorial Optimization.

\bibitem[Kaufman et~al.(2011)Kaufman, Rosset, and Perlich]{Kaufman2011}
Shachar Kaufman, Saharon Rosset, and Claudia Perlich.
\newblock Leakage in data mining: Formulation, detection, and avoidance.
\newblock In \emph{Proceedings of the ACM SIGKDD International Conference on Knowledge Discovery and Data Mining}, pages 556--563. ACM, 2011.
\newblock \doi{10.1145/2020408.2020496}.

\bibitem[Kohavi and Provost(1998)]{Kohavi1998}
Ron Kohavi and Foster Provost.
\newblock Glossary of terms.
\newblock \emph{Machine Learning}, 30\penalty0 (2--3):\penalty0 271--274, 1998.
\newblock \doi{10.1023/A:1017181826899}.

\bibitem[Kraul et~al.(2023)Kraul, Seizinger, and Brunner]{kraul2023}
Sebastian Kraul, Markus Seizinger, and Jens~O. Brunner.
\newblock Machine learning-supported prediction of dual variables for the cutting stock problem with an application in stabilized column generation.
\newblock \emph{INFORMS Journal on Computing}, 35\penalty0 (3):\penalty0 692--709, 2023.
\newblock \doi{10.1287/ijoc.2023.1277}.

\bibitem[Le et~al.(2022)Le, Oktian, and Kim]{Le2022}
Thi-Thu-Huong Le, Yustus~Eko Oktian, and Howon Kim.
\newblock {XGBoost} for imbalanced multiclass classification-based industrial {Internet of Things} intrusion detection systems.
\newblock \emph{Sustainability}, 14\penalty0 (14), 2022.
\newblock ISSN 2071-1050.
\newblock \doi{10.3390/su14148707}.

\bibitem[Manning et~al.(2008)Manning, Raghavan, and Sch{\"u}tze]{Manning2008}
Christopher~D. Manning, Prabhakar Raghavan, and Hinrich Sch{\"u}tze.
\newblock \emph{Introduction to Information Retrieval}.
\newblock Cambridge University Press, Cambridge, UK, 2008.
\newblock ISBN 978-0-521-86571-5.
\newblock \doi{10.1017/CBO9780511809071}.

\bibitem[McNemar(1947)]{McNemar1947}
Quinn McNemar.
\newblock Note on the sampling error of the difference between correlated proportions or percentages.
\newblock \emph{Psychometrika}, 12\penalty0 (2):\penalty0 153--157, 1947.
\newblock \doi{10.1007/BF02295996}.

\bibitem[Morabit et~al.(2021)Morabit, Desaulniers, and Lodi]{Morabit2021}
Mouad Morabit, Guy Desaulniers, and Andrea Lodi.
\newblock Machine-learning-based column selection for column generation.
\newblock \emph{Transportation Science}, 55\penalty0 (4):\penalty0 815--831, 2021.
\newblock \doi{10.1287/trsc.2021.1045}.

\bibitem[Morabit et~al.(2023)Morabit, Desaulniers, and Lodi]{morabit2022}
Mouad Morabit, Guy Desaulniers, and Andrea Lodi.
\newblock Machine-learning--based arc selection for constrained shortest path problems in column generation.
\newblock \emph{INFORMS Journal on Optimization}, 5\penalty0 (2):\penalty0 191--210, 2023.
\newblock \doi{10.1287/ijoo.2022.0082}.

\bibitem[Nair et~al.(2021)Nair, Bartunov, Gimeno, von Glehn, Lichocki, Lobov, O'Donoghue, Sonnerat, Tjandraatmadja, Wang, Addanki, Hapuarachchi, Keck, Keeling, Kohli, Ktena, Li, Vinyals, and Zwols]{Nair2021}
Vinod Nair, Sergey Bartunov, Felix Gimeno, Ingrid von Glehn, Pawel Lichocki, Ivan Lobov, Brendan O'Donoghue, Nicolas Sonnerat, Christian Tjandraatmadja, Pengming Wang, Ravichandra Addanki, Tharindi Hapuarachchi, Thomas Keck, James Keeling, Pushmeet Kohli, Sofia~Ira Ktena, Yujia Li, Oriol Vinyals, and Yori Zwols.
\newblock Solving mixed integer programs using neural networks, 2021.
\newblock URL \url{https://arxiv.org/abs/2012.13349}.

\bibitem[Pecin et~al.(2017{\natexlab{a}})Pecin, Contardo, Desaulniers, and Uchoa]{Pecin2017b}
Diego Pecin, Claudio Contardo, Guy Desaulniers, and Eduardo Uchoa.
\newblock New enhancements for the exact solution of the vehicle routing problem with time windows.
\newblock \emph{INFORMS Journal on Computing}, 29\penalty0 (3):\penalty0 489--502, 2017{\natexlab{a}}.
\newblock \doi{10.1287/ijoc.2016.0744}.

\bibitem[Pecin et~al.(2017{\natexlab{b}})Pecin, Pessoa, Poggi, and Uchoa]{Pecin2017a}
Diego Pecin, Artur Pessoa, Marcus Poggi, and Eduardo Uchoa.
\newblock Improved branch-cut-and-price for capacitated vehicle routing.
\newblock \emph{Mathematical Programming Computation}, 9\penalty0 (1):\penalty0 61--100, 2017{\natexlab{b}}.
\newblock \doi{10.1007/s12532-016-0108-8}.

\bibitem[Pessoa et~al.(2020)Pessoa, Sadykov, Uchoa, and Vanderbeck]{Pessoa2020}
Artur Pessoa, Ruslan Sadykov, Eduardo Uchoa, and Fran{\c{c}}ois Vanderbeck.
\newblock A generic exact solver for vehicle routing and related problems.
\newblock \emph{Mathematical Programming}, 183\penalty0 (1--2):\penalty0 483--523, 2020.
\newblock \doi{10.1007/s10107-020-01523-z}.

\bibitem[Rastgar-Amini et~al.(2025)Rastgar-Amini, Aloise, Contardo, and Desaulniers]{Rastgar2025}
Farin Rastgar-Amini, Daniel Aloise, Claudio Contardo, and Guy Desaulniers.
\newblock Data mining-driven shift enumeration for accelerating the solution of large-scale personnel scheduling problems.
\newblock \emph{ACM Transactions on Evolutionary Learning and Optimization}, 5\penalty0 (4), 2025.
\newblock ISSN 2688-299X.
\newblock \doi{10.1145/3709013}.

\bibitem[Sadykov et~al.(2019)Sadykov, Vanderbeck, Pessoa, Tahiri, and Uchoa]{Sadykov2019}
Ruslan Sadykov, Fran{\c{c}}ois Vanderbeck, Artur Pessoa, Issam Tahiri, and Eduardo Uchoa.
\newblock Primal heuristics for branch and price: The assets of diving methods.
\newblock \emph{INFORMS Journal on Computing}, 31\penalty0 (2):\penalty0 251--267, 2019.
\newblock \doi{10.1287/ijoc.2018.0822}.

\bibitem[Satop{\"a}{\"a} et~al.(2011)Satop{\"a}{\"a}, Albrecht, Irwin, and Raghavan]{Satopaa2011}
Ville~A. Satop{\"a}{\"a}, Jeannie~R. Albrecht, David~E. Irwin, and Barath Raghavan.
\newblock Finding a ``{Kneedle}'' in a haystack: Detecting knee points in system behavior.
\newblock In \emph{Proceedings of the 31st International Conference on Distributed Computing Systems Workshops (ICDCSW)}, pages 166--171, Minneapolis, MN, USA, 2011. IEEE.
\newblock \doi{10.1109/ICDCSW.2011.20}.

\bibitem[Shen et~al.(2022)Shen, Sun, Li, Eberhard, and Ernst]{Shen2022}
Yunzhuang Shen, Yuan Sun, Xiaodong Li, Andrew Eberhard, and Andreas Ernst.
\newblock Enhancing column generation by a machine-learning-based pricing heuristic for graph coloring.
\newblock \emph{Proceedings of the AAAI Conference on Artificial Intelligence}, 36\penalty0 (9):\penalty0 9926--9934, 2022.
\newblock \doi{10.1609/aaai.v36i9.21230}.

\bibitem[Shwartz-Ziv and Armon(2022)]{shwartzziv2022}
Ravid Shwartz-Ziv and Amitai Armon.
\newblock Tabular data: Deep learning is not all you need.
\newblock \emph{Information Fusion}, 81:\penalty0 84--90, 2022.
\newblock ISSN 1566-2535.
\newblock \doi{10.1016/j.inffus.2021.11.011}.

\bibitem[Solomon(1987)]{Solomon1987}
Marius~M. Solomon.
\newblock Algorithms for the {V}ehicle {R}outing and {S}cheduling {P}roblems with {T}ime {W}indow {C}onstraints.
\newblock \emph{Operations Research}, 35\penalty0 (2):\penalty0 254--265, 1987.
\newblock \doi{10.1287/opre.35.2.254}.

\bibitem[Spieckermann et~al.(2025)Spieckermann, Minner, and Schiffer]{Spieckermann2025}
Caroline Spieckermann, Stefan Minner, and Maximilian Schiffer.
\newblock Reduce-then-optimize for the fixed-charge transportation problem.
\newblock \emph{Transportation Science}, 59\penalty0 (3):\penalty0 540--564, 2025.
\newblock \doi{10.1287/trsc.2023.0407}.

\bibitem[Stone(1974)]{Stone1974}
Mervyn Stone.
\newblock Cross-validatory choice and assessment of statistical predictions.
\newblock \emph{Journal of the Royal Statistical Society: Series B (Methodological)}, 36\penalty0 (2):\penalty0 111--133, 1974.
\newblock \doi{10.1111/j.2517-6161.1974.tb00994.x}.

\bibitem[Sun et~al.(2021)Sun, Ernst, Li, and Weiner]{sun2021}
Yuan Sun, Andreas Ernst, Xiaodong Li, and Jake Weiner.
\newblock Generalization of machine learning for problem reduction: a case study on travelling salesman problems.
\newblock \emph{OR Spectrum}, 43\penalty0 (3):\penalty0 607--633, 2021.
\newblock ISSN 1436-6304.
\newblock \doi{10.1007/s00291-020-00604-x}.

\bibitem[Sun et~al.(2023)Sun, Ernst, Li, and Weiner]{sun2023}
Yuan Sun, Andreas~T. Ernst, Xiaodong Li, and Jake Weiner.
\newblock Learning to generate columns with application to vertex coloring.
\newblock In \emph{International Conference on Learning Representations (ICLR)}, 2023.
\newblock URL \url{https://openreview.net/forum?id=JHW30A4DXtO}.

\bibitem[Yuan et~al.(2024)Yuan, Fang, and Song]{Yuan2024}
Haofeng Yuan, Lichang Fang, and Shiji Song.
\newblock A reinforcement-learning-based multiple-column selection strategy for column generation.
\newblock In \emph{Proceedings of the Thirty-Eighth {AAAI} Conference on Artificial Intelligence}, volume~38, pages 8209--8216, 2024.
\newblock \doi{10.1609/aaai.v38i8.28661}.

\bibitem[Zhang et~al.(2022)Zhang, Jia, and Shang]{Zhang2022}
Ping Zhang, Yiqiao Jia, and Youlin Shang.
\newblock Research and application of {XGBoost} in imbalanced data.
\newblock \emph{International Journal of Distributed Sensor Networks}, 18\penalty0 (6), 2022.
\newblock \doi{10.1177/15501329221106935}.

\end{thebibliography}

\let\clearpage\origclearpage

\end{document}